\documentclass[letterpaper]{article} 
\usepackage{aaai2027_arxiv}

\usepackage[hyphens]{url}  
\usepackage{graphicx} 
\usepackage{natbib}  
\usepackage{caption} 
\usepackage{booktabs}
\usepackage{amsfonts}
\usepackage{amsmath}
\usepackage{amssymb}
\usepackage[table]{xcolor}
\usepackage{makecell}
\usepackage{tabularx}
\usepackage{array}
  \usepackage{multirow}

\definecolor{delayblue1}{RGB}{207,226,243}
\definecolor{delayblue2}{RGB}{220,234,247}
\definecolor{delayblue3}{RGB}{231,241,249}
\definecolor{delayblue4}{RGB}{241,247,252}

\newcommand{\bestresult}[1]{\cellcolor{delayblue2}#1}
\newcommand{\secondbestresult}[1]{\cellcolor{delayblue4}#1}
\DeclareRobustCommand{\bestlabel}{%
  \begingroup
  \setlength{\fboxsep}{1pt}%
  \colorbox{delayblue2}{\strut best}%
  \endgroup}
\DeclareRobustCommand{\secondbestlabel}{%
  \begingroup
  \setlength{\fboxsep}{1pt}%
  \colorbox{delayblue4}{\strut second-best}%
  \endgroup}
\DeclareRobustCommand{\rankingnote}{%
  Shading marks \bestlabel{} and \secondbestlabel{} results.}
\DeclareRobustCommand{\pairwisenote}{%
  The \bestlabel{} value of each pairwise comparison is highlighted.}
\DeclareRobustCommand{\avgnote}{%
  Avg. averages each difficulty group across delays; the macro average is the
  unweighted mean over four difficulty groups and is computed before rounding.}

  \definecolor{arxivblue}{HTML}{293681}
  \usepackage[colorlinks=true, linkcolor=arxivblue, citecolor=arxivblue, urlcolor=arxivblue]{hyperref}

\title{Real-Time VLAs with World Model Foresight}
\author{
    Kangye Ji\textsuperscript{\rm 1}\equalcontrib,
    Lei Bai\textsuperscript{\rm 1}\equalcontrib,
    Huanan Liu\textsuperscript{\rm 1},
    Ye Li\textsuperscript{\rm 1},
    Hanyun Cui\textsuperscript{\rm 1},\\
    Liuyang Song\textsuperscript{\rm 3},
    Chenglei Wu\textsuperscript{\rm 2},
    Hongbo Zhang\textsuperscript{\rm 3},
    Yuan Meng\textsuperscript{\rm 1}\corresponding,
    Zhi Wang\textsuperscript{\rm 1}\corresponding
}
\affiliations{
    \textsuperscript{\rm 1}Tsinghua University\quad
    \textsuperscript{\rm 2}Velabot AI\quad
    \textsuperscript{\rm 3}Peking University\\[5pt]
    {\large\url{https://wm4vla.github.io}}
}

\begin{document}

\maketitle

\begin{abstract}
The high inference latency of vision-language-action (VLA) policies remains a
major obstacle to real-time robot control. Asynchronous action chunking overlaps
VLA inference with robot execution, but each new chunk is still planned from a
stale visual observation, causing observation--execution misalignment. We propose
\textsc{WM4VLA}, a real-time VLA inference framework that mitigates this
misalignment by forecasting the execution-time observation. \textsc{WM4VLA} follows an execution-aligned
schedule that coordinates ongoing robot execution with sequential world-model
forecasting and VLA inference. As the robot executes committed actions, the
world model first forecasts the execution-time observation, and the VLA then
plans the next chunk from that forecast. Because forecasting precedes VLA inference, every
millisecond of world-model latency extends the required forecast horizon,
tightly coupling forecasting accuracy and speed. \textsc{WM4VLA} addresses this
coupling through two key designs, namely a horizon-conditioned world model that learns
action-conditioned dynamics and directly forecasts the observation at the
scheduled horizon without generating intermediate frames, and an end-to-end acceleration scheme that reduces latency from $4.18\,\mathrm{s}$ to $31.3\,\mathrm{ms}$ on a single consumer-grade NVIDIA RTX 4090 GPU\@.
To evaluate \textsc{WM4VLA}, we conduct challenging experiments in simulation
on Kinetix and Meta-World, and on a real-world dynamic conveyor-picking task. Our method outperforms real-time asynchronous VLA baselines
both without and with policy retraining, demonstrating the
feasibility of world-model foresight for high-fidelity real-time control.
\end{abstract}

\section{Introduction}

\begin{figure}[!t]
    \centering
    \includegraphics[width=0.98\columnwidth]{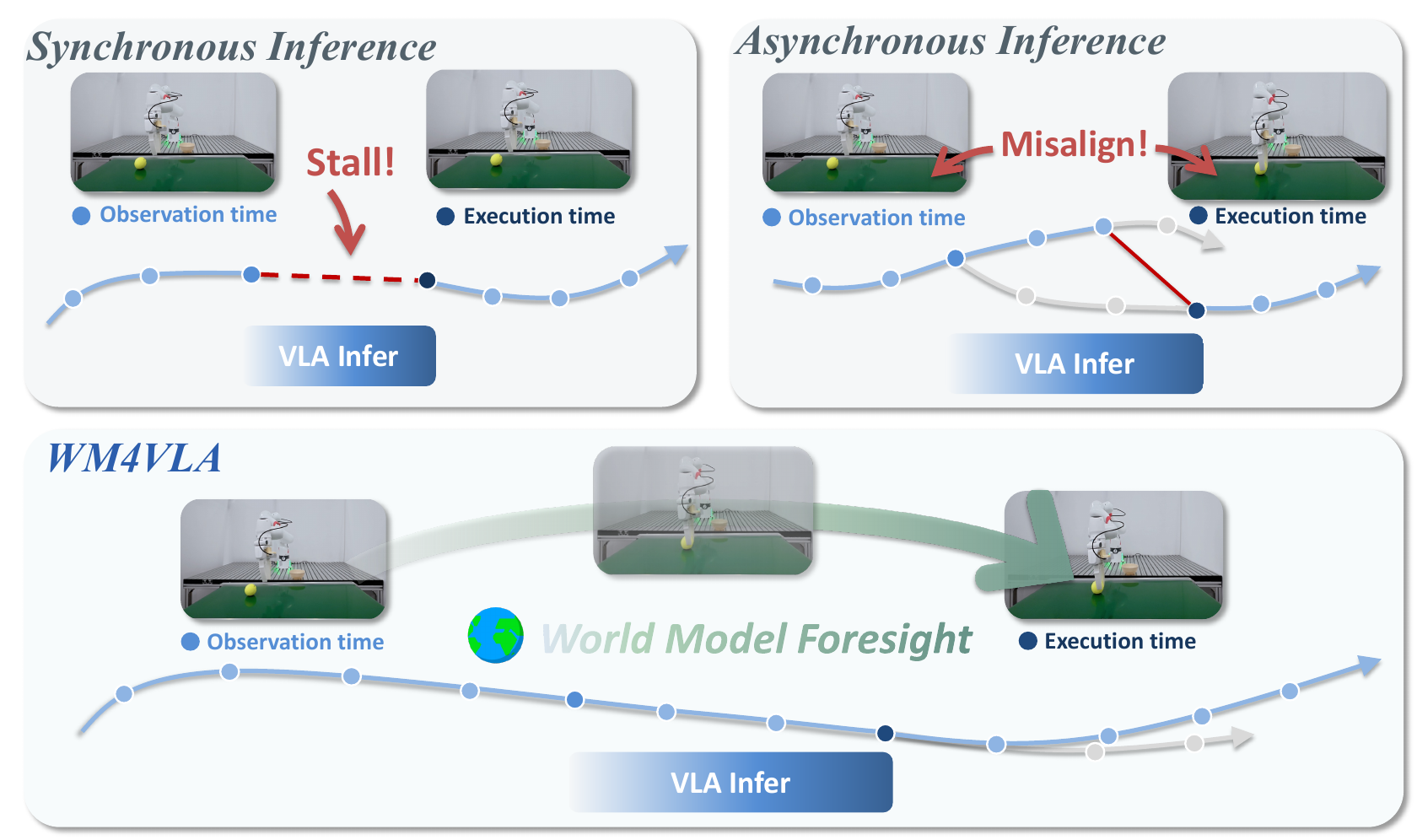}
    \caption{Overview of \textsc{WM4VLA}. Synchronous inference stalls robot
    execution. Although asynchronous inference avoids these stalls, it
    introduces observation--execution misalignment due to visual staleness.
    \textsc{WM4VLA} bridges this misalignment by forecasting the execution-time
    observation before VLA inference.}
    \label{fig:teaser}
\end{figure}

Vision-language-action (VLA) policies map language instructions and visual
observations directly to robot actions, enabling a wide range of manipulation
tasks~\cite{rt2,openvla,illusion_of_success}. Yet their high inference latency remains a major
obstacle to real-time control, as generating one action chunk can take on the
order of 100\,ms. Under synchronous execution, the robot remains idle during
this interval, causing motion to stop and restart at every replanning step.
Recent real-time VLA systems therefore use asynchronous inference, generating
the next chunk while the current one is still being
executed~\cite{rtc,ttac,remac,vlash,faster}.

Asynchronous inference removes inter-chunk stalls but introduces visual
staleness. Each new chunk is planned from the frame available when
inference begins, and by the time that chunk takes control, both the robot and the
scene may have moved. Existing approaches reduce this temporal gap by
conditioning on the committed action prefix~\cite{rtc,ttac,remac} or by
propagating the proprioceptive state to the expected execution
time~\cite{vlash}. Neither refreshes the visual observation. Instead, they update what
the policy knows about the robot, not what it sees~\cite{vlash,deflect}. In
Figure~\ref{fig:teaser}, the target moves along the belt while the next chunk
is generated, causing the robot to reach for where the target used to be. We
refer to the gap between the planning observation and the scene at execution as
\emph{observation--execution misalignment}.

World models forecast how observations evolve under
actions~\cite{daydreamer,dream2manipulate}, offering a natural way to mitigate
this misalignment. In asynchronous control, the actions executed during
inference are already committed, so the conditioning signal is available in
advance. From the current observation and these actions, a world model can
predict the execution-time observation, letting the VLA plan from what the robot
is about to see rather than what it saw when inference started. Realizing this
idea requires a schedule specifying when forecasting starts and which future
observation it targets.

In this paper, we propose \textsc{WM4VLA}, a real-time VLA inference framework
that mitigates observation--execution misalignment by forecasting the
execution-time observation. \textsc{WM4VLA} follows an execution-aligned
schedule that coordinates ongoing robot execution with sequential world-model
forecasting and VLA inference. As the robot executes committed actions, the
world model first forecasts the execution-time observation, and the VLA then
plans the next chunk from that forecast.
However, this scheduling pipeline poses two challenges for the world model. First, it
must forecast the execution-time observation at the exact horizon specified
by the schedule, because a forecast at a mismatched horizon is still temporally
misaligned when the next chunk begins. Second, forecasting accuracy and speed
are tightly coupled. Because world-model forecasting precedes VLA inference in
the pipeline, every millisecond of world-model latency extends the required
forecast horizon and makes accurate forecasting harder. We therefore ask whether
a world model can forecast the execution-time observation accurately and fast
enough for real-time VLA inference.

\textsc{WM4VLA} addresses these challenges through two core designs. First, a
horizon-conditioned world model directly predicts the scheduled future
observation from the committed action prefix, bypassing intermediate-frame
generation. The prefix specifies how the scene evolves, while horizon
conditioning specifies when the forecast lands, allowing one model to serve the
varying horizons of the scheduler. Second, an end-to-end acceleration scheme
optimizes the complete image-to-image path, cutting latency from 4.18\,s to 31.3\,ms on one NVIDIA RTX 4090 GPU for a
\(133.5\times\) speedup.

To further adapt the VLA to predicted observations, we introduce
\textsc{WM4VLA+}, which pairs each forecast with the robot state and expert
action at its target time. Training on these predicted inputs narrows the
distribution gap between real-observation training and forecast-conditioned
inference.

In summary, our main contributions are threefold.
\begin{itemize}
    \item We propose \textsc{WM4VLA}, an execution-aligned VLA inference
    framework that mitigates observation--execution misalignment by forecasting
    execution-time observations.

    \item We realize this framework through a
    horizon-conditioned world model that directly predicts the scheduled future
    observation, and an end-to-end acceleration scheme that makes forecasting
    practical for real-time VLA inference. We further introduce
    \textsc{WM4VLA+} to adapt the policy to the forecast distribution.

    \item We conduct experiments on Kinetix, Meta-World MT50, and a real-world
    dynamic conveyor-picking task with a Franka Research 3 robot, showing
    consistent gains in delay robustness with both frozen and adapted policies.
\end{itemize}

\section{Related Work}

\paragraph{Asynchronous VLA Execution.}
Asynchronous VLA execution overlaps inference with ongoing control, but the next
chunk is conditioned on earlier information. RTC inpaints the uncommitted action
tail at inference time, whereas Training-Time RTC, REMAC, and Legato incorporate
continuation during training~\cite{rtc,ttac,remac,legato}. VLASH propagates
proprioceptive state, while other methods adapt the execution horizon, correct
stale chunks, or reduce serving latency~\cite{vlash,adaptive_chunking,deflect,
faster,tsdp,elegantvla,spvla,bac,testtime_sparsity,sparse_actiongen,evo,
realtimewam}. F2F-AP predicts
object flow from image history to construct future-aware observations for a
jointly trained diffusion policy~\cite{f2fap}, while EagleVLA predicts
execution-time features within a VLM backbone~\cite{jetsonpi}.
\textsc{WM4VLA} instead forecasts full RGB from a source frame and committed
actions at a latency-calibrated horizon.

\paragraph{World Models for Visual Foresight.}
Classical visual foresight, latent imagination, and vision-language model
predictive control use action-conditioned prediction inside a planner or
training loop~\cite{deepvisualforesight,daydreamer,dream2manipulate,vlmpc}.
Recent VLA methods move prediction closer to the policy. ForeAct provides
subgoal images, PACT-WAM and LingBot-VA jointly generate future video and
actions in unified models, and VPP and FoMoVLA supply predictive visual
features for policy learning~\cite{foreact,futurevla,vpp,lingbotva,fomovla}.
Fast-LeWM and LaWAM instead forecast compact latent
representations~\cite{fastlewm,lawam}. These approaches couple prediction with
planning or policy-specific training rather than supplying execution-aligned
RGB inputs for general VLAs.
\section{Preliminaries}

\paragraph{VLA Inference Delay.}
We consider a language-conditioned action-chunking policy
\begin{equation}
    U_q = \pi_{\theta}(o_q,s_q,x),
\end{equation}
where $o_q$ and $s_q$ are the visual observation and robot state available when
policy inference starts at controller step $q$, and $x$ is the task instruction.
Following previous works~\cite{rtc,remac,faster}, let
$\Delta t$ denote the control period and $\delta_{\mathrm{VLA}}$ the
end-to-end latency from submitting the policy input until the corresponding
action chunk becomes available. We define the discrete VLA inference delay as
\begin{equation}
    d
    =
    \left\lceil
        \frac{\delta_{\mathrm{VLA}}}{\Delta t}
    \right\rceil.
    \label{eq:vla_inference_delay}
\end{equation}
Thus, an inference call submitted at step $q$ can first be used by the
controller at step $q+d$.

\paragraph{Asynchronous Execution.}
Unlike synchronous execution, asynchronous execution launches inference for the
next action chunk before the committed actions are exhausted~\cite{rtc,vlash}.
The controller continues executing these actions during the $d$-step inference
delay, so action generation and execution overlap. Although $U_q$ is conditioned
on $o_q$, it is used from step $q+d$, after the robot and environment may have
evolved. Consequently, $o_q$ may no longer represent the state encountered when
$U_q$ begins execution, producing
\emph{observation--execution misalignment}~\cite{vlash,deflect,jetsonpi}.
\section{Method}

We propose \textsc{WM4VLA}, a real-time VLA inference framework that mitigates
observation--execution misalignment by forecasting the execution-time
observation. We first establish an execution-aligned scheduling pipeline that
links forecasting latency to the required future horizon. To directly predict
the scheduled observation across varying horizons, we design a
horizon-conditioned world model, with real-time efficiency enabled by an
end-to-end acceleration scheme. Finally, we adapt the VLA on these forecasts to
close the visual gap.

\subsection{Execution-Aligned Scheduling Pipeline}
\label{sec:execution_aligned_scheduling}

\begin{figure}[!t]
    \centering
    \includegraphics[width=\columnwidth]{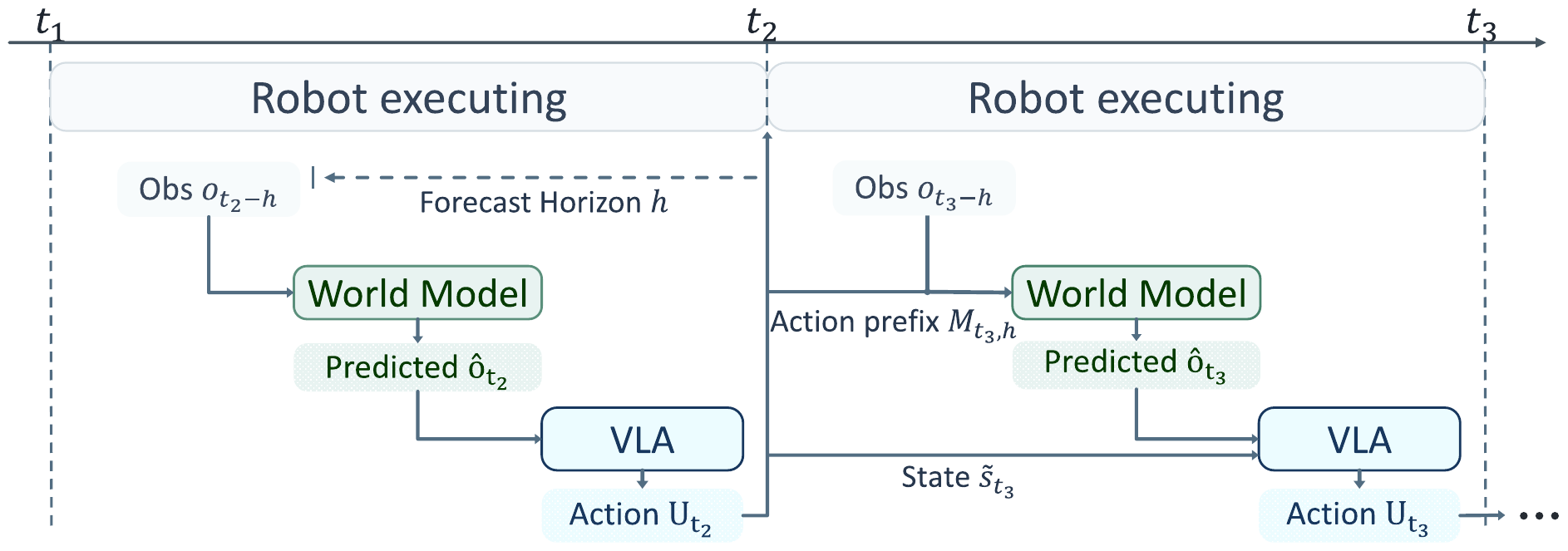}
    \caption{Execution-aligned \textsc{WM4VLA} pipeline. During committed-action
    execution, the world model forecasts the execution-time observation at
    horizon $h$ from an earlier observation and the committed action prefix.
    The VLA then plans the next action chunk from this forecast.}
    \label{fig:execution_pipeline}
\end{figure}

Asynchronous methods hide VLA latency by executing committed actions while
the next chunk is generated~\cite{rtc}. However, the observation used to start
inference becomes stale before that chunk is executed. \textsc{WM4VLA}
addresses this misalignment by placing world-model forecasting before VLA
inference. For a chunk that starts at step $t$, forecasting begins at
$q=t-h$ from observation $o_{t-h}$ and targets $o_t$. The robot continues
executing the committed $h$-step action prefix during both inference stages.

Let $\delta_{\mathrm{WM}}$ and $\delta_{\mathrm{VLA}}$ denote the end-to-end
world-model and VLA latencies, and let $\Delta t$ be the control period. The
forecast horizon must cover their serial computation time,
\begin{equation}
    \begin{aligned}
        T_{\mathrm{comp}}
        &=\delta_{\mathrm{WM}}+\delta_{\mathrm{VLA}},
        \qquad
        h_{\min}
        =\left\lceil\frac{T_{\mathrm{comp}}}{\Delta t}\right\rceil,\\
        T_{\mathrm{stall}}
        &=\left[T_{\mathrm{comp}}-h\Delta t\right]_{+},
        \qquad
        \left[\,\cdot\,\right]_{+}=\max(\cdot,0).
    \end{aligned}
    \label{eq:pipeline_delay_constraint}
\end{equation}
A feasible schedule therefore requires $h\geq h_{\min}$ under continuous
launch, and stalls for $T_{\mathrm{stall}}$ when $h<h_{\min}$. Under
step-aligned execution, each stage starts on a step boundary, giving
$h=d_{\mathrm{WM}}+d\geq h_{\min}$, where
$d_{\mathrm{WM}}=\lceil\delta_{\mathrm{WM}}/\Delta t\rceil$ and $d$ is the
discrete VLA delay from Eq.~\eqref{eq:vla_inference_delay}. Faster
world-model inference therefore reduces the required horizon and avoids
control stalls.

The two inference stages are
\begin{equation}
    \begin{aligned}
        \hat{o}_t
        &=
        \mathcal{W}_{\phi}
        \bigl(o_{t-h}, M_{t,h}, \bar h, x\bigr),\\
        U_t
        &=
        \pi_{\theta}\bigl(\hat{o}_t, \tilde{s}_t, x\bigr),
    \end{aligned}
    \label{eq:execution_aligned_inference}
\end{equation}
where $M_{t,h}$ is the committed action prefix, $\bar h$ is the normalized
horizon, and $x$ is the task instruction. We forecast only RGB observations,
while $\tilde{s}_t$ is an execution-time robot state available causally to the
VLA, for example through controller propagation as in VLASH~\cite{vlash}.
Execution-aligned forecasting starts once the required observation and action
history is available. Before then, each benchmark uses the fallback in
Appendix~\ref{app:kinetix_details} or~\ref{app:metaworld_protocol}.

\subsection{Horizon-Conditioned World Model}
\label{sec:horizon_conditioned_wm}

\begin{figure}[!t]
    \centering
    \includegraphics[width=0.60\columnwidth]{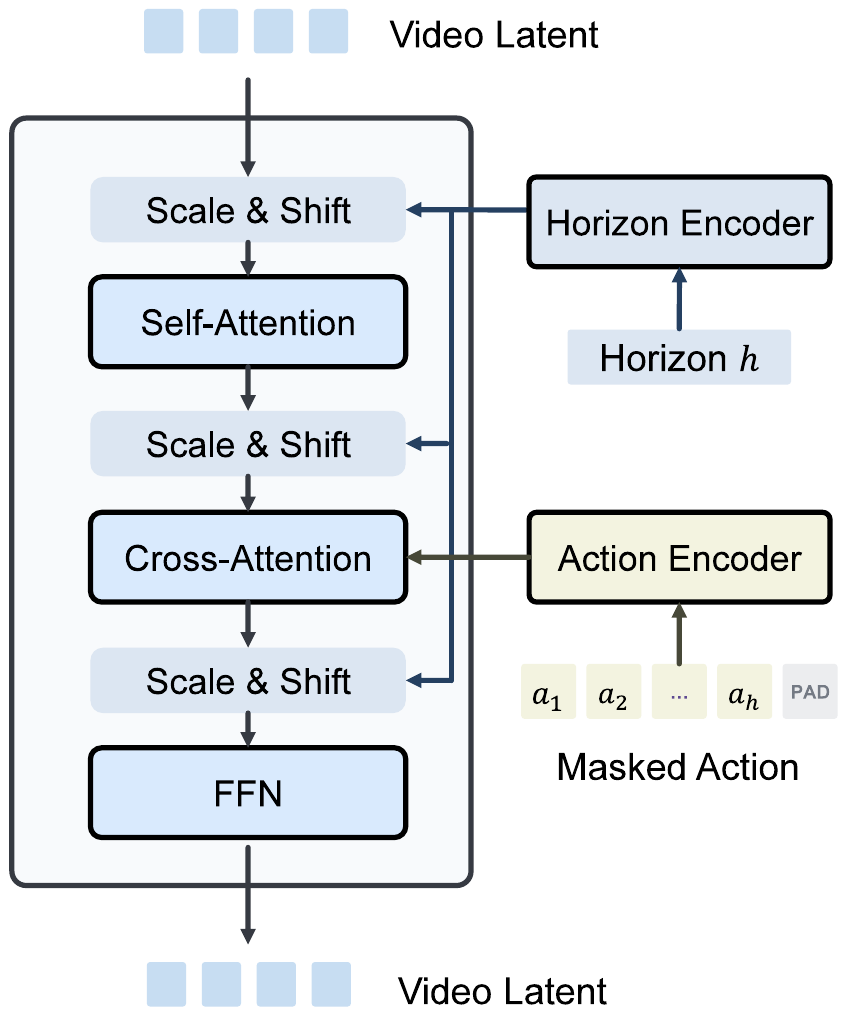}
    \caption{Horizon and action conditioning in the DiT block.
    The normalized forecast horizon is injected through AdaLN modulation pathways, while the masked committed-action prefix
    is encoded into action tokens for cross-attention.}
    \label{fig:horizon_conditioned_architecture}
\end{figure}

The scheduler needs the execution-time observation for the next chunk, not a
video of every intermediate state. We therefore train a skip-dynamics world
model that directly predicts this target observation from a source image, the
actions that will be executed, and the desired horizon. Figure~\ref{fig:horizon_conditioned_architecture}
shows how these two conditions enter each DiT block.

\paragraph{Execution-Aligned Prediction.}
At step $t$, we learn
\begin{equation}
    \left(o_{t-h},M_{t,h},\bar h,x\right)
    \longmapsto o_t,
    \qquad h\in\mathcal{F}_{\mathrm{WM}},
    \label{eq:skip_dynamics}
\end{equation}
where $\mathcal{F}_{\mathrm{WM}}$ is the set of training horizons. Each
training pair uses the expert actions over $[t-h,t)$ and only $o_t$ as the
visual target. This supervision matches the next chunk boundary and avoids
rolling out intermediate frames, where prediction errors can accumulate.

\paragraph{Horizon and Action Conditioning.}
At step $t-h$, the actions over $[t-h,t)$ have not yet been executed, but the
controller has already committed to them. We store these actions in a
fixed-length masked sequence. Let $D\geq\max\mathcal{F}_{\mathrm{WM}}$ be the
maximum sequence length and $m$ the action dimension. We define
$M_{t,h}\in\mathbb{R}^{D\times(m+1)}$ as
\begin{equation}
    M_{t,h}[j]
    =
    \begin{cases}
        [a^{\mathrm{com}}_{t-h+j};1], & 0\leq j<h,\\
        [\mathbf{0}_m;0], & h\leq j<D.
    \end{cases}
    \label{eq:masked_action_prefix}
\end{equation}
The final value marks whether a slot is valid and separates a real zero action
from padding. A shared encoder maps each slot to an action token and adds
positional embeddings. We concatenate the sequence with the task-text tokens,
\begin{equation}
    C_{t,h}
    =
    [E_x(x);E_A(M_{t,h})],
    \label{eq:action_context}
\end{equation}
and supply the concatenated tokens to every DiT block through cross-attention.

The action sequence specifies what the robot will do, whereas the horizon
specifies when the target observation should occur. We normalize the horizon as
\begin{equation}
    \bar h = \frac{h-1}{D-1},
    \qquad 1\leq h\leq D,
    \label{eq:normalized_horizon}
\end{equation}
and map it to an embedding that modulates the flow-timestep and adaptive
layer-normalization pathways. Explicit horizon conditioning thus lets one model
predict across horizons while keeping a fixed-length action input.

\paragraph{Multi-Horizon Training.}
We initialize the action-conditioned rectified-flow~\cite{rectifiedflow} DiT
$\mathcal{W}_{\phi}$ from Cosmos-Predict2.5-2B~\cite{cosmos}. To reuse its video
backbone for direct prediction, we represent each source--target pair as a
five-frame \emph{pseudo-video}
\begin{equation}
    X_{t,h}=[o_{t-h},o_t,o_t,o_t,o_t],
    \label{eq:pseudo_video}
\end{equation}
in which the target frame is repeated to fill the temporal window the backbone
expects.
Temporal compression produces a source condition $z_c$ and a target latent
$z_0$. For noise $\epsilon\sim\mathcal{N}(\mathbf{0},\mathbf{I})$ and flow time
$\sigma$, we optimize
\begin{equation}
    \begin{aligned}
        z_{\sigma}
        &=(1-\sigma)z_0+\sigma\epsilon,\\
        \mathcal{L}_{\mathrm{RF}}(\phi)
        &=
        \mathbb{E}\bigl[
          \|
            v_{\phi}(z_{\sigma},\sigma;z_c,C_{t,h},\bar h)
            -(\epsilon-z_0)
          \|_2^2
        \bigr].
    \end{aligned}
    \label{eq:world_model_rf}
\end{equation}
Sampling $h$ across $\mathcal{F}_{\mathrm{WM}}$ trains one model to predict at
all supported forecast horizons.

\subsection{End-to-End Acceleration Scheme}
\label{sec:end_to_end_acceleration}

Each forecast requires VAE encoding of the input observation, repeated DiT
evaluations over multiple denoising steps, and VAE decoding of the predicted
latents back to pixels, and framework execution and kernel launches introduce
additional overhead. We address these costs jointly through guidance-free
inference, DMD2 distillation, a lightweight VAE, full-graph compilation,
source-only encoding, and selective decoding. Together, these techniques reduce
image-to-image latency from $4.18\,\mathrm{s}$ to $31.3\,\mathrm{ms}$ on a
single NVIDIA RTX 4090, yielding a $133.5\times$ speedup.

\paragraph{Guidance-Free Inference.}
Every inference call already supplies image, text, action, and horizon
conditions. We therefore train and distill without classifier-free guidance
and evaluate only the conditional branch, removing one DiT forward pass from
each denoising step.

\paragraph{DMD2 Distillation.}
We distill the post-trained rectified-flow teacher with DMD2~\cite{dmd2}. The
student is trained with one to four denoising steps, which supports different
compute budgets.

\paragraph{LightVAE.}
We distill the Wan2.1 tokenizer~\cite{wan} into a LightVAE on robot observations
while preserving the latent space expected by the DiT. This lowers both
encoding and decoding cost without changing the denoiser.

\paragraph{Full-Graph Compilation.}
The profiled configuration fixes the batch size, resolution, latent grid, and
conditioning shapes. We therefore compile the complete student DiT as a static
graph and reuse it after warm-up, reducing framework and kernel-launch
overhead.

\paragraph{Source-Only Encoding.}
Only the source image is available when forecasting starts. We encode this
image once and zero-pad the remaining latent slots required by the fixed DiT
layout, avoiding VAE computation on unused pixel inputs.

\paragraph{Selective Decoding.}
The VLA consumes only the first forecast, so we decode that image rather than
the full pseudo-video. The resulting frozen student
$\mathcal{W}_{\phi_S}$ is used for both offline VLA adaptation and
evaluation-time forecasting.

\subsection{Foresight-Aware VLA Adaptation}
\label{sec:vla_adaptation}

Although \textsc{WM4VLA} supports a frozen VLA, deployment replaces real camera
observations with world-model forecasts, creating a visual input-distribution
gap. Following related work that trains action prediction on world-model
latents~\cite{lawam,mind}, \textsc{WM4VLA+} post-trains the VLA with forecasts
from the same frozen student $\mathcal{W}_{\phi_S}$ used at inference.

For each target step $t$ in demonstration episode $e$, we assign a horizon
$h_{e,t}\in\mathcal{F}_{\mathrm{adapt}}\subseteq\mathcal{F}_{\mathrm{WM}}$
and generate the forecast $\hat{o}_{e,t}$ with the frozen student. Replacing
only RGB while keeping $s_{e,t}$, $x_e$, and $U^{\star}_{e,t}$, we optimize
\begin{equation}
    \theta^{\star}
    =\arg\min_{\theta}\mathbb{E}_{(e,t)}[
        \mathcal{L}_{\mathrm{VLA}}(
            \pi_{\theta}(\hat{o}_{e,t},s_{e,t},x_e),
            U^{\star}_{e,t}
        )
    ].
    \label{eq:vla_adaptation_objective}
\end{equation}
This deployment-matched supervision further narrows the distribution gap between real and predicted observations.
\begin{figure*}[t]
\centering
\includegraphics[width=1.00\textwidth]{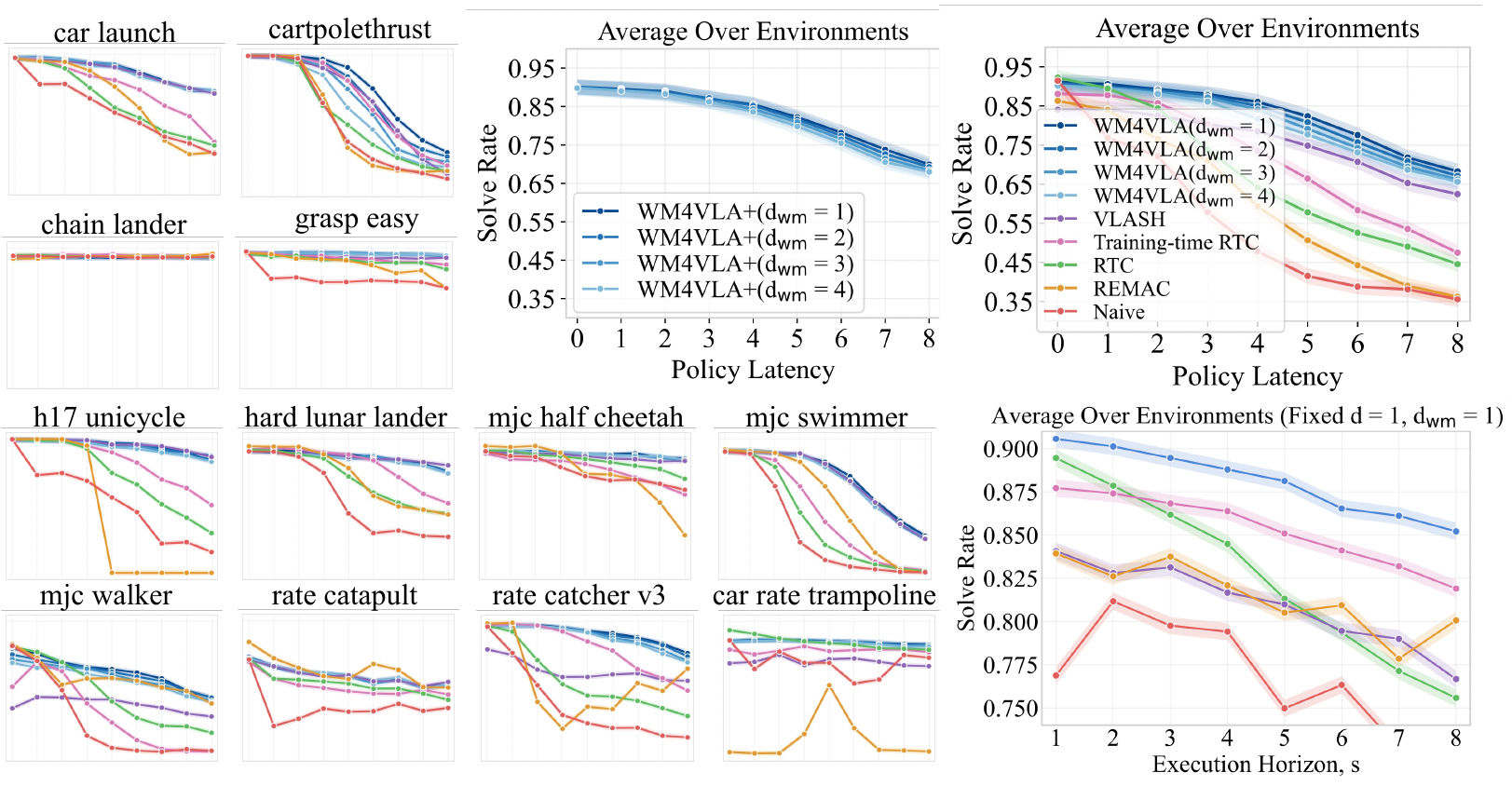}
\caption{Kinetix solve rates across policy delay, world-model delay, and
execution horizon $s$. All panels except top-center share the top-right legend.
Per-task panels and top-right compare \textsc{WM4VLA} against baselines across
policy delays, top-center evaluates \textsc{WM4VLA+} after multi-delay
adaptation, and bottom-right varies $s$ at $d_{\pi}=1$ and $d_{\mathrm{WM}}=1$.}
\label{fig:kinetix_wm4vla}
\end{figure*}

\section{Experiments}
\label{sec:experiments}

We evaluate \textsc{WM4VLA} and \textsc{WM4VLA+} on Kinetix, Meta-World MT50,
and real-world dynamic conveyor picking to test delay robustness, policy
adaptation, and real-time inference efficiency.
Appendix~\ref{app:model_transferability} evaluates transfer across
world models and VLA backbones, and the remaining appendices report design
analyses, statistical tests, protocols, and training details.

\begin{table}[t]
\centering
\small
\setlength{\tabcolsep}{2.3pt}
\renewcommand{\arraystretch}{1.04}
\begin{tabular}{@{}lccccc}
\specialrule{1.2pt}{0pt}{0pt}
\textbf{Method} & \textbf{Easy} & \textbf{Med.} & \textbf{Hard} &
\textbf{V.\,Hard} & \textbf{Macro} \\
\specialrule{0.9pt}{0pt}{0pt}

Pretrained (no delay) & 78.21 & 55.45 & 65.00 & 52.00 & 62.67 \\
\midrule

\rowcolor{gray!15}
\multicolumn{6}{c}{\textit{\textbf{VLA Inference Delay $d=1$}}} \\
\specialrule{0.6pt}{0pt}{0pt}
Naive Async & \secondbestresult{74.05}
            & 51.82
            & \secondbestresult{55.56}
            & 39.33
            & 55.19 \\
RTC         & \bestresult{75.48}
            & \secondbestresult{54.85}
            & 55.00
            & \secondbestresult{42.00}
            & \secondbestresult{56.83} \\
\textsc{WM4VLA} & 73.09
                 & \bestresult{55.76}
                 & \bestresult{58.89}
                 & \bestresult{48.00}
                 & \bestresult{58.93} \\
\midrule

\rowcolor{gray!15}
\multicolumn{6}{c}{\textit{\textbf{VLA Inference Delay $d=2$}}} \\
\specialrule{0.6pt}{0pt}{0pt}
Naive Async & 72.38
            & \secondbestresult{49.09}
            & \bestresult{60.56}
            & 32.67
            & \secondbestresult{53.67} \\
RTC         & \secondbestresult{73.10}
            & 46.67
            & 52.22
            & \secondbestresult{41.33}
            & 53.33 \\
\textsc{WM4VLA} & \bestresult{73.79}
                 & \bestresult{54.85}
                 & \secondbestresult{54.44}
                 & \bestresult{43.33}
                 & \bestresult{56.61} \\
\midrule

\rowcolor{gray!15}
\multicolumn{6}{c}{\textit{\textbf{VLA Inference Delay $d=3$}}} \\
\specialrule{0.6pt}{0pt}{0pt}
Naive Async & \secondbestresult{73.09}
            & \secondbestresult{45.76}
            & \secondbestresult{50.56}
            & 36.67
            & 51.52 \\
RTC         & \bestresult{74.64}
            & \bestresult{46.36}
            & 46.67
            & \secondbestresult{39.33}
            & \secondbestresult{51.75} \\
\textsc{WM4VLA} & 67.14
                 & 41.82
                 & \bestresult{62.78}
                 & \bestresult{49.33}
                 & \bestresult{55.27} \\
\midrule

\rowcolor{gray!15}
\multicolumn{6}{c}{\textit{\textbf{VLA Inference Delay $d=4$}}} \\
\specialrule{0.6pt}{0pt}{0pt}
Naive Async & \bestresult{72.74}
            & \secondbestresult{44.85}
            & \secondbestresult{37.78}
            & \secondbestresult{42.67}
            & \secondbestresult{49.51} \\
RTC         & \secondbestresult{72.26}
            & 43.94
            & \secondbestresult{37.78}
            & 38.67
            & 48.16 \\
\textsc{WM4VLA} & 68.57
                 & \bestresult{46.36}
                 & \bestresult{51.67}
                 & \bestresult{44.67}
                 & \bestresult{52.82} \\

\specialrule{1.2pt}{0pt}{0pt}
\end{tabular}
\caption{Success rates (\%) on Meta-World MT50 without policy
adaptation across four VLA inference delays. The macro average is the
unweighted mean over four difficulty levels and is computed before rounding.
\rankingnote}
\label{tab:main_exp_result}
\end{table}

\begin{table}[t]
\centering
\small
\setlength{\tabcolsep}{2.3pt}
\renewcommand{\arraystretch}{1.04}
\begin{tabular}{@{}lccccc}
\specialrule{1.2pt}{0pt}{0pt}
\textbf{Method} & \textbf{Easy} & \textbf{Med.} & \textbf{Hard} &
\textbf{V.\,Hard} & \textbf{Macro} \\
\specialrule{0.9pt}{0pt}{0pt}

\rowcolor{gray!15}
\multicolumn{6}{c}{\textit{\textbf{VLA Inference Delay $d=1$}}} \\
\specialrule{0.6pt}{0pt}{0pt}
Training-Time RTC & \secondbestresult{76.66}
                  & 51.21
                  & 57.22
                  & 42.00
                  & 56.77 \\
VLASH             & 67.02
                  & 37.27
                  & 55.00
                  & 32.67
                  & 47.99 \\
REMAC             & 75.60
                  & \secondbestresult{56.06}
                  & \secondbestresult{63.89}
                  & \secondbestresult{42.67}
                  & \secondbestresult{59.55} \\
\textsc{WM4VLA+}  & \bestresult{77.98}
                  & \bestresult{58.48}
                  & \bestresult{74.44}
                  & \bestresult{57.33}
                  & \bestresult{67.06} \\
\midrule

\rowcolor{gray!15}
\multicolumn{6}{c}{\textit{\textbf{VLA Inference Delay $d=2$}}} \\
\specialrule{0.6pt}{0pt}{0pt}
Training-Time RTC & \bestresult{77.26}
                  & 47.27
                  & 51.67
                  & 39.33
                  & 53.88 \\
VLASH             & 67.74
                  & 41.52
                  & \secondbestresult{63.89}
                  & 34.67
                  & 51.95 \\
REMAC             & 72.98
                  & \secondbestresult{55.45}
                  & 61.67
                  & \secondbestresult{42.00}
                  & \secondbestresult{58.02} \\
\textsc{WM4VLA+}  & \secondbestresult{75.00}
                  & \bestresult{61.82}
                  & \bestresult{67.78}
                  & \bestresult{58.00}
                  & \bestresult{65.65} \\
\midrule

\rowcolor{gray!15}
\multicolumn{6}{c}{\textit{\textbf{VLA Inference Delay $d=3$}}} \\
\specialrule{0.6pt}{0pt}{0pt}
Training-Time RTC & \bestresult{77.50}
                  & 40.30
                  & 48.33
                  & \secondbestresult{43.33}
                  & 52.37 \\
VLASH             & 67.26
                  & 40.30
                  & \bestresult{67.22}
                  & 38.67
                  & 53.36 \\
REMAC             & \secondbestresult{72.38}
                  & \secondbestresult{50.91}
                  & 54.44
                  & 40.67
                  & \secondbestresult{54.60} \\
\textsc{WM4VLA+}  & 71.55
                  & \bestresult{51.52}
                  & \secondbestresult{65.56}
                  & \bestresult{55.33}
                  & \bestresult{60.99} \\
\midrule

\rowcolor{gray!15}
\multicolumn{6}{c}{\textit{\textbf{VLA Inference Delay $d=4$}}} \\
\specialrule{0.6pt}{0pt}{0pt}
Training-Time RTC & \bestresult{76.07}
                  & 40.30
                  & 40.56
                  & \secondbestresult{36.67}
                  & 48.40 \\
VLASH             & 63.69
                  & 30.61
                  & \bestresult{67.22}
                  & 32.00
                  & 48.38 \\
REMAC             & \secondbestresult{72.86}
                  & \secondbestresult{48.18}
                  & 49.44
                  & 32.67
                  & \secondbestresult{50.78} \\
\textsc{WM4VLA+}  & 72.74
                  & \bestresult{51.52}
                  & \secondbestresult{65.56}
                  & \bestresult{46.00}
                  & \bestresult{58.95} \\

\specialrule{1.2pt}{0pt}{0pt}
\end{tabular}
\caption{Success rates (\%) on Meta-World MT50 with policy adaptation.
The delay settings and averaging convention follow
Table~\ref{tab:main_exp_result}. \rankingnote}
\label{tab:main_exp_result_plus}
\end{table}

\subsection{Experimental Setup}
\label{sec:experimental_setup}

\paragraph{Kinetix.}
Following prior work~\citep{rtc,vlash,remac}, we evaluate 12 dynamic Kinetix
environments~\citep{matthews2025kinetix} with one shared world model over
2,048 episodes per setting, reporting task solve rates and their unweighted
mean. Writing $d_{\pi}$ for policy delay $d$, we vary
$d_{\mathrm{WM}}\in\{1,2,3,4\}$ and $d_{\pi}\in\{0,\ldots,8\}$, spanning
forecast horizons $h=d_{\mathrm{WM}}+d_{\pi}\in\{1,\ldots,12\}$ in control
steps.

\paragraph{Meta-World MT50.}
We evaluate all 50 Meta-World tasks~\citep{yu2020meta} over 10 trials across
three seeds in four difficulty groups and report their unweighted macro
average~\citep{shukor2025smolvla}. We test delays $d\in\{1,2,3,4\}$ and map
discrete delay--horizon pairs from the measured $31.3\,\mathrm{ms}$
world-model and $63.7\,\mathrm{ms}$ VLA latencies, with the full
conversion in Appendix~\ref{app:metaworld_protocol}.

\paragraph{Real-world deployment.}
We evaluate dynamic conveyor picking on a Franka Research 3 robot using two RGB
views, with 50 trials per method. The $\pi_{0.5}$ VLA~\citep{pi05} and accelerated world
model share a single NVIDIA RTX 4090 GPU\@. The controller runs at
$20\,\mathrm{Hz}$, the VLA predicts $H=50$ actions, and replanning occurs after
$s=16$ executed actions, with the full protocol in
Appendix~\ref{app:real_world_details}.

\paragraph{Baselines.}
We use two comparison groups to separate forecasting from policy training.
Naive Async, RTC~\citep{rtc}, and \textsc{WM4VLA} share a frozen VLA.
Training-Time RTC~\citep{ttac}, VLASH~\citep{vlash}, REMAC~\citep{remac}, and
\textsc{WM4VLA+} adapt the VLA to their deployment inputs.

\subsection{Experimental Results}
\label{sec:experimental_results}

\subsubsection{Kinetix}
\label{sec:kinetix_experiments}

Kinetix isolates temporal alignment under controlled policy delay. We compare
\textsc{WM4VLA} with Naive Async using the same frozen policy. At $d_{\pi}=8$ and $d_{\mathrm{WM}}=1$ in Figure~\ref{fig:kinetix_wm4vla}, their solve rates are $68.3\%$ and about
$36\%$, respectively. Naive Async still acts on the state observed
before inference, whereas \textsc{WM4VLA} predicts the environment state
expected when the next action chunk begins. The methods remain close on
\emph{chain lander} but diverge on faster-changing tasks. This task-level
pattern is the expected signature of better temporal alignment, as forecasting
matters most when the scene changes substantially during inference.

\subsubsection{Meta-World MT50}
\label{sec:metaworld_results}

We first keep the VLA frozen so that the comparison isolates forecasting.
\textsc{WM4VLA} achieves the highest macro average at every delay in
Table~\ref{tab:main_exp_result}. Relative to RTC, its across-delay advantage is
concentrated on Hard tasks, rising from $47.92\%$ to $56.95\%$, and Very Hard
tasks, rising from $40.33\%$ to $46.33\%$. This pattern is informative because
a real but stale image can be sufficient for simple tasks, whereas harder
interactions benefit when temporal alignment matters more than forecast error.

We then adapt only the VLA. In Table~\ref{tab:main_exp_result_plus},
\textsc{WM4VLA+} ranks first at every delay and raises the across-delay macro
average over its frozen counterpart from $55.91\%$ to $63.17\%$, from
$58.93\%$ to $67.06\%$ at $d=1$ and from $52.82\%$ to $58.95\%$ at $d=4$,
confirming that policy adaptation complements execution-time forecasting by
helping the policy interpret predicted images. With the same $\pi_{0.5}$
backbone and across-delay protocol including forecasting cost, \textsc{WM4VLA+}
reaches $63.17\%$ macro success versus $58.92\%$ for
F2F-AP~\citep{f2fap}, $34.39\%$ for AHEAD~\citep{ahead}, and $31.06\%$ for
EagleVLA~\citep{jetsonpi}, as summarized in
Appendix~\ref{sec:foresight_baselines}.

\subsubsection{Real-World Evaluation}
\label{sec:real_world_experiments}

\begin{table}[t]
\centering
\small
\setlength{\tabcolsep}{8.0pt}
\renewcommand{\arraystretch}{1.05}
\begin{tabular}{lcc}
\specialrule{1.2pt}{0pt}{0pt}
\textbf{Method}
& \textbf{Success Rate} $\uparrow$
& \textbf{Completion Time (s)} $\downarrow$ \\
\specialrule{0.9pt}{0pt}{0pt}
Sync
& 23/50 (46\%)
& 26.15 \\
Naive Async
& 20/50 (40\%)
& 25.36 \\
RTC
& \secondbestresult{26/50 (52\%)}
& \secondbestresult{19.72} \\
\textsc{WM4VLA}
& \bestresult{31/50 (62\%)}
& \bestresult{18.04} \\
\specialrule{1.2pt}{0pt}{0pt}
\end{tabular}
\caption{Real-world conveyor picking over 50 trials, with completion time
averaged over successful trials. \rankingnote}
\label{tab:real_world_success}
\end{table}

Real hardware makes the timing trade-off concrete. Sync uses a fresh image but
pauses while the ball keeps moving. Naive Async removes these pauses, yet both its
observation and the first actions in the returned chunk are already stale
when execution resumes. Continuous motion therefore does not fix stale
perception.

\begin{figure*}[t]
\centering
\includegraphics[width=0.90\textwidth]{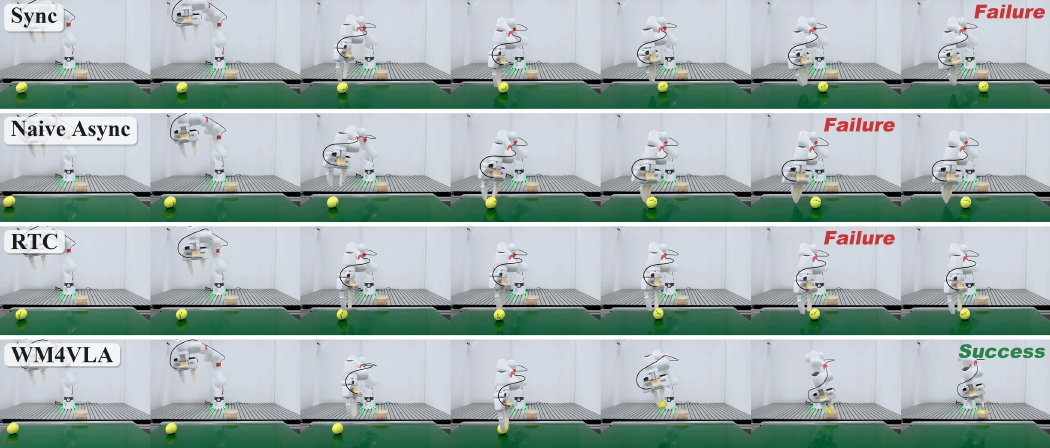}
\caption{Qualitative real-world comparison on a Franka Research 3 robot.
Time progresses from left to right, and rows show synchronous execution (Sync),
naive asynchronous execution (Naive Async), RTC, and \textsc{WM4VLA}. The
illustrated Sync, Naive Async, and RTC rollouts fail, whereas the
\textsc{WM4VLA} rollout succeeds.}
\label{fig:franka_real_world}
\end{figure*}

\begin{figure}[t]
\centering
\includegraphics[width=0.94\columnwidth]{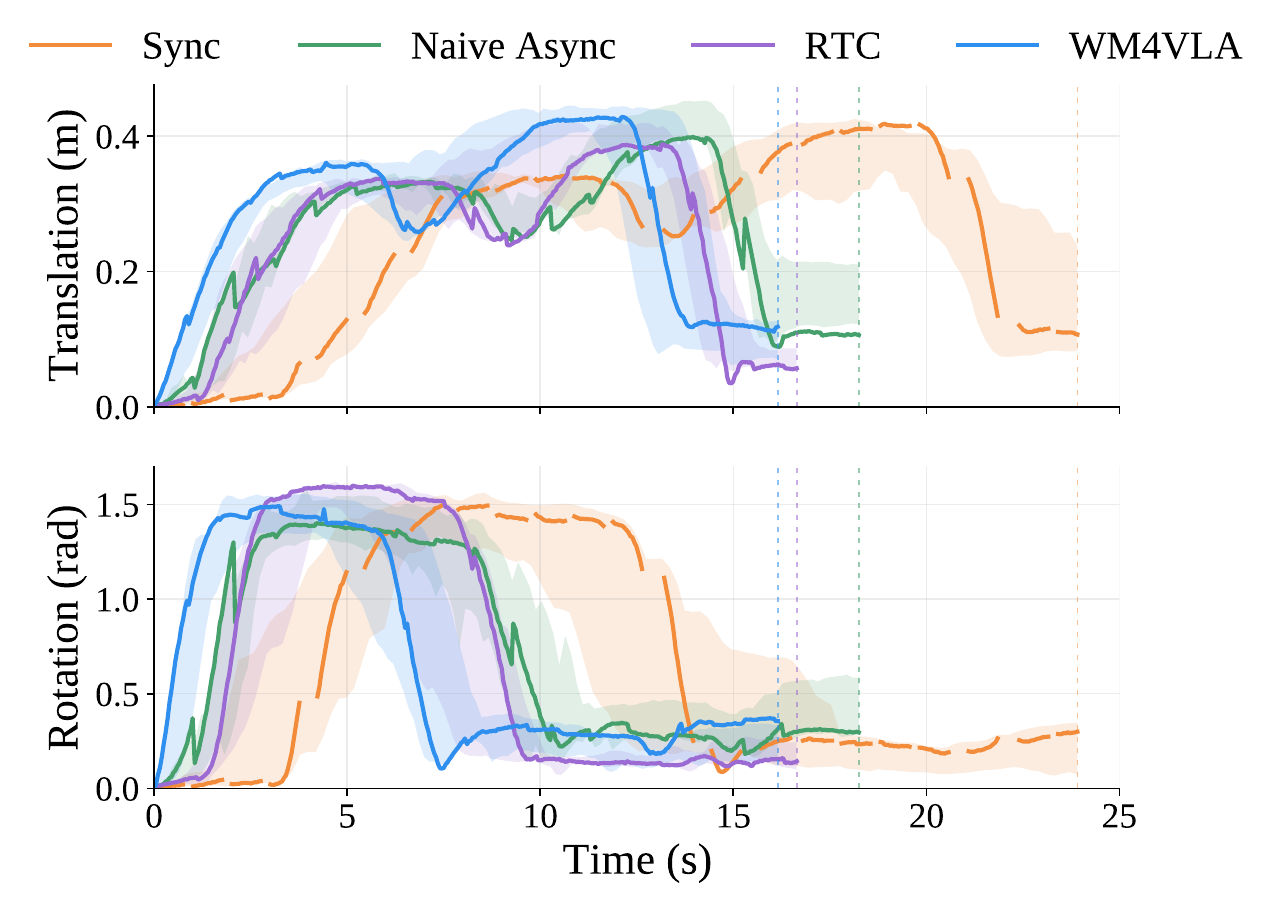}
\caption{End-effector translation and rotation in successful real-world trials.
Each curve is one rollout, breaks mark gaps above $75\,\mathrm{ms}$,
shading shows the 10th--90th percentiles, and dashed lines mark
completion times.}
\label{fig:real_world_trajectory}
\end{figure}

RTC improves the action boundary by matching the returned chunk to the actions
already in progress, raising success from $40\%$ to $52\%$. It still lacks a
fresh visual estimate at that boundary. \textsc{WM4VLA} instead predicts both
camera views at the next chunk start and combines them with the propagated
robot state, reaching $62\%$ success in Table~\ref{tab:real_world_success}.
Figure~\ref{fig:franka_real_world} illustrates these failures beside a
successful \textsc{WM4VLA} grasp, while
Figure~\ref{fig:real_world_trajectory} shows Sync pauses as trajectory breaks
and the earliest completion for \textsc{WM4VLA}.

\subsection{Ablation Studies}
\label{sec:ablation_studies}

\paragraph{Isolating visual forecasting.}
Holding the frozen policy, schedule, and execution horizon fixed, we swap only
the VLA observation among the stale frame $o_{t-h}$, the \textsc{WM4VLA}
forecast $\hat{o}_t$, and the oracle future observation $o_t$. On Meta-World
averaged over $d=1$--$4$, macro success rises from $47.56\%$ with stale images
to $55.91\%$ with forecasts and $60.53\%$ with oracle images, recovering
$64.4\%$ of the oracle gain. On Kinetix at $d_{\pi}=8$, averaging over
$d_{\mathrm{WM}}=1$--$4$ raises the solve rate from $12.05\%$ with stale states
$o_{t-h}$, which incur the full scheduler delay $h=d_{\mathrm{WM}}+d_{\pi}$ rather than $d_{\pi}$ alone,
to $66.80\%$ with forecasts against $87.59\%$ with oracle states, as
detailed in Appendix~\ref{sec:forecast_isolation}.

\paragraph{Effect of policy adaptation.}
Holding the world model, scheduler, and delay calibration fixed, updating only
the VLA on world-model forecasts raises the across-delay macro average from
$55.91\%$ to $63.17\%$ across $d=1$--$4$, with positive task-level gains across
all three seeds in Appendix~\ref{app:metaworld_seed_sensitivity}.
With GR00T-N1.6~\citep{groot_n1}, adaptation also raises the macro average at every delay while
some difficulty groups decline, as reported in
Table~\ref{tab:gr00t_result}. The gain thus reflects aggregate compatibility with predicted images rather
than uniform improvement per group.

\paragraph{Multi-horizon versus horizon-specific training.}
Under a matched data budget, one shared multi-horizon predictor improves PSNR
by $1.74$--$2.80\,\mathrm{dB}$ and SSIM by $0.0036$--$0.0094$ over six
horizon-specific models, as shown in Table~\ref{tab:mixed_vs_single}.
One checkpoint therefore serves every scheduler horizon while outperforming
dedicated models at each, though longer forecasts remain harder,
as illustrated in Figure~\ref{fig:wm_checkpoint_scaling}.

\subsection{Inference Efficiency}
\label{sec:efficiency_results}

In Table~\ref{tab:acceleration_ablation}, the full acceleration pipeline cuts
image-to-image latency from $4178.7$ to $31.3\,\mathrm{ms}$ for a
$133.5\times$ speedup, while raising PSNR from $34.43$ to $37.33\,\mathrm{dB}$
and SSIM from $0.959$ to $0.981$. Remaining below half of the $64\,\mathrm{ms}$
VLA latency keeps the required forecast horizon short. Under the same adapted
VLA and Meta-World protocol over $d=1$--$4$, the $31.3\,\mathrm{ms}$ student
reaches $63.17\%$ macro success, closely matching the $63.40\%$ achieved by the
$4.18\,\mathrm{s}$ teacher.

\begin{table}[t]
\centering
\small
\setlength{\tabcolsep}{4.0pt}
\renewcommand{\arraystretch}{1.04}
\begin{tabularx}{\columnwidth}{@{}>{\raggedright\arraybackslash}Xccc@{}}
\toprule
\textbf{Configuration}
& \makecell{\textbf{Latency} \\ \textbf{(ms)} $\downarrow$}
& \makecell{\textbf{PSNR} \\ \textbf{(dB)} $\uparrow$}
& \textbf{SSIM} $\uparrow$ \\
\midrule
Base world model
    & \textit{4178.7} & \textit{34.4253} & \textit{0.9589} \\
$+$ No classifier-free guidance
    & \textit{2259.7} & \textit{34.6639} & \textit{0.9598} \\
$+$ DMD2 distillation
    & \textit{127.4} & \textit{35.1295} & \textit{0.9637} \\
$+$ LightVAE
    & \textit{96.2} & \textit{37.3378} & \textit{0.9807} \\
$+$ Full-graph compilation
    & \textit{42.9} & \textit{37.3296} & \textit{0.9807} \\
$+$ Source-only encoding
    & \textit{34.9} & \textit{37.3297} & \textit{0.9807} \\
$+$ Selective decoding
    & \textit{31.3} & \textit{37.3296} & \textit{0.9807} \\
\bottomrule
\end{tabularx}
\caption{Acceleration ablation on an NVIDIA RTX 4090. Rows from DMD2 onward use
one denoising step, with PSNR and SSIM measured against real future frames.}
\label{tab:acceleration_ablation}
\end{table}
\section{Limitations}
Co-deploying the world model and VLA increases GPU memory requirements, which
may complicate deployment on resource-constrained edge devices, and model
compression or memory-efficient co-deployment could help extend the framework
to such platforms. Conditioning the world model on a single visual frame also
limits explicit velocity perception for independently moving objects, while
longer forecast horizons can accumulate prediction error. Multi-frame history or streaming KV caches offer a promising direction for
richer motion cues under tight latency budgets.
\section{Conclusion}

We introduce a new paradigm for real-time VLA execution that shifts asynchronous
control from compensating for stale frames to aligning perception with action
execution. Realizing this paradigm through fast world-model foresight, we show
that visual prediction in the real-time loop is already practical and yields
strong gains under staleness. Because it decouples foresight from the policy
backbone, this paradigm holds broad potential and will continue to benefit as
world models grow faster, sharper, and physically grounded.
\section*{Acknowledgments}
This work is supported by the National Natural Science Foundation of China (Grant No. 92467204, 62472249, and 62402264), and the Shenzhen Science and Technology Program (Grant No. JCYJ20220818101014030 and KJZD20240903102300001).

\bibliography{references}

\clearpage
\appendix
\paragraph{Organization.}
We evaluate transferability across world models and VLA backbones in
Appendix~\ref{app:model_transferability}, analyze world-model design choices in
Appendix~\ref{sec:ablation_analysis}, report Meta-World statistical analyses in
Appendix~\ref{app:metaworld_statistics}, and detail experimental protocols and
training pipelines in Appendices~\ref{app:experimental_protocols}
and~\ref{app:metaworld_forecasting_stack}.

\section{Transferability Analysis}
\label{app:model_transferability}

We evaluate how \textsc{WM4VLA} transfers beyond our main Meta-World pairing of
Cosmos-Predict2.5-2B and $\pi_{0.5}$ by substituting one component at a time
under the same evaluation protocol. Appendix~\ref{sec:world_model_transfer}
replaces the world model with DreamDojo while retaining $\pi_{0.5}$, and
Appendix~\ref{sec:vla_backbone_generalization} retains Cosmos-Predict2.5-2B
while replacing $\pi_{0.5}$ with GR00T-N1.6.

\subsection{World-Model Capability Transfer}
\label{sec:world_model_transfer}

We test whether capabilities acquired through broader action-aware world-model
pretraining transfer to downstream control. We transfer \textsc{WM4VLA} from
Cosmos-Predict2.5-2B to DreamDojo~\citep{dreamdojo} while retaining the same
Meta-World post-training and forecast-then-act deployment procedure. DreamDojo
is initialized from Cosmos-Predict2.5 and subsequently pretrained on human
interaction videos using latent-action conditioning.

\begin{table}[!ht]
\centering
\small
\setlength{\tabcolsep}{4.0pt}
\renewcommand{\arraystretch}{1.02}

\resizebox{\columnwidth}{!}{%
\begin{tabular}{clccccc}
\specialrule{1.2pt}{0pt}{0pt}
\textbf{$d$} & \textbf{World Model} & \textbf{Easy} & \textbf{Med.} &
\textbf{Hard} & \textbf{V. Hard} & \textbf{Macro Avg.} \\
\specialrule{0.9pt}{0pt}{0pt}

\rowcolor{gray!15}
\multicolumn{7}{c}{\textit{\textbf{Frozen VLA (\textsc{WM4VLA})}}} \\
\specialrule{0.6pt}{0pt}{0pt}
\multirow{2}{*}{$1$} & Cosmos    & 73.09 & 55.76 & 58.89 & 48.00 & 58.93 \\
                     & DreamDojo & \bestresult{75.71} & \bestresult{56.36} &
                       \bestresult{65.00} & \bestresult{52.00} &
                       \bestresult{62.27} \\
\addlinespace[1pt]
\multirow{2}{*}{$2$} & Cosmos    & 73.79 & \bestresult{54.85} &
                       \bestresult{54.44} & 43.33 & \bestresult{56.61} \\
                     & DreamDojo & \bestresult{73.93} & 47.27 & 53.33 &
                       \bestresult{50.00} & 56.13 \\
\addlinespace[1pt]
\multirow{2}{*}{$3$} & Cosmos    & 67.14 & 41.82 & 62.78 &
                       \bestresult{49.33} & 55.27 \\
                     & DreamDojo & \bestresult{70.00} & \bestresult{45.45} &
                       \bestresult{68.33} & 46.00 & \bestresult{57.45} \\
\addlinespace[1pt]
\multirow{2}{*}{$4$} & Cosmos    & 68.57 & 46.36 & \bestresult{51.67} &
                       44.67 & 52.82 \\
                     & DreamDojo & \bestresult{71.43} & \bestresult{60.00} &
                       50.00 & \bestresult{50.00} & \bestresult{57.86} \\
\addlinespace[1pt]
\multirow{2}{*}{Avg.} & Cosmos    & 70.65 & 49.70 & 56.95 & 46.33 & 55.91 \\
                      & DreamDojo & \bestresult{72.77} & \bestresult{52.27} &
                        \bestresult{59.17} & \bestresult{49.50} &
                        \bestresult{58.43} \\
\midrule

\rowcolor{gray!15}
\multicolumn{7}{c}{\textit{\textbf{Adapted VLA (\textsc{WM4VLA+})}}} \\
\specialrule{0.6pt}{0pt}{0pt}
\multirow{2}{*}{$1$} & Cosmos    & 77.98 & \bestresult{58.48} & 74.44 &
                       \bestresult{57.33} & 67.06 \\
                     & DreamDojo & \bestresult{79.29} & 58.18 &
                       \bestresult{78.33} & 56.00 & \bestresult{67.95} \\
\addlinespace[1pt]
\multirow{2}{*}{$2$} & Cosmos    & 75.00 & \bestresult{61.82} &
                       \bestresult{67.78} & \bestresult{58.00} &
                       \bestresult{65.65} \\
                     & DreamDojo & \bestresult{77.14} & 57.27 & 66.67 &
                       50.00 & 62.77 \\
\addlinespace[1pt]
\multirow{2}{*}{$3$} & Cosmos    & 71.55 & 51.52 & 65.56 &
                       \bestresult{55.33} & \bestresult{60.99} \\
                     & DreamDojo & \bestresult{77.50} & \bestresult{53.64} &
                       \bestresult{70.00} & 38.00 & 59.78 \\
\addlinespace[1pt]
\multirow{2}{*}{$4$} & Cosmos    & 72.74 & 51.52 & 65.56 &
                       \bestresult{46.00} & 58.95 \\
                     & DreamDojo & \bestresult{75.00} & \bestresult{52.73} &
                       \bestresult{76.67} & 38.00 & \bestresult{60.60} \\
\addlinespace[1pt]
\multirow{2}{*}{Avg.} & Cosmos    & 74.32 & \bestresult{55.83} & 68.33 &
                        \bestresult{54.17} & \bestresult{63.17} \\
                      & DreamDojo & \bestresult{77.23} & 55.46 &
                        \bestresult{72.92} & 45.50 & 62.78 \\

\specialrule{1.2pt}{0pt}{0pt}
\end{tabular}%
}
\caption{Meta-World success (\%) after transferring \textsc{WM4VLA} from the
Cosmos-Predict2.5-2B (Cosmos) world model to DreamDojo at four VLA inference
delays. Each two-row group compares world models under a fixed policy variant.
\pairwisenote{} \avgnote}
\label{tab:dreamdojo_result}
\end{table}

World-model capability transfer improves downstream control when the VLA is
held fixed. In Table~\ref{tab:dreamdojo_result}, transferring from
Cosmos-Predict2.5-2B to DreamDojo raises the across-delay macro average from
$55.91\%$ to $58.43\%$, improving at three of the four delay settings. Across
delays, Easy rises from $70.65\%$ to $72.77\%$, Medium from $49.70\%$ to
$52.27\%$, Hard from $56.95\%$ to $59.17\%$, and Very Hard from $46.33\%$ to
$49.50\%$. The broader action-aware pretraining of DreamDojo therefore carries
into downstream control.

After policy adaptation, the two world models reach comparable macro averages,
$63.17\%$ versus $62.78\%$, with DreamDojo raising Hard success from $68.33\%$
to $72.92\%$ while trailing on Very Hard, $45.50\%$ versus $54.17\%$, as
switching the world model also shifts the forecast distribution used during
adaptation.

\subsection{Generalization Across VLA Backbones}
\label{sec:vla_backbone_generalization}

We next test generalization across VLA backbones by replacing $\pi_{0.5}$ with
GR00T-N1.6,\footnote{\url{https://research.nvidia.com/labs/gear/gr00t-n1_6/}}
the VLA model from NVIDIA for generalist humanoid robots. GR00T-N1.6 combines a
vision-language module with a diffusion-transformer action head, making it
architecturally distinct from $\pi_{0.5}$.

\begin{table}[!ht]
\centering
\small
\setlength{\tabcolsep}{5.0pt}
\renewcommand{\arraystretch}{1.08}

\resizebox{\columnwidth}{!}{%
\begin{tabular}{lccccc}
\specialrule{1.2pt}{0pt}{0pt}
\textbf{Method} & \textbf{Easy} & \textbf{Med.} & \textbf{Hard} &
\textbf{V. Hard} & \textbf{Macro Avg.} \\
\specialrule{0.9pt}{0pt}{0pt}

Base policy (no delay) & 72.50 & 50.91 & 41.67 & 44.00 & 52.27 \\
\midrule

\rowcolor{gray!15}
\multicolumn{6}{c}{\textit{\textbf{VLA Inference Delay $d=1$}}} \\
\specialrule{0.6pt}{0pt}{0pt}
\textsc{RTC}
& 58.10
& 16.97
& 12.22
& 15.33
& 25.66 \\
\textsc{VLASH}
& 63.81
& 20.30
& 20.00
& 23.33
& 31.86 \\
\textsc{WM4VLA}
& \secondbestresult{64.64}
& \bestresult{40.00}
& \secondbestresult{32.22}
& \bestresult{48.00}
& \secondbestresult{46.22} \\
\textsc{WM4VLA+}
& \bestresult{67.86}
& \secondbestresult{33.33}
& \bestresult{40.00}
& \secondbestresult{46.00}
& \bestresult{46.80} \\
\midrule

\rowcolor{gray!15}
\multicolumn{6}{c}{\textit{\textbf{VLA Inference Delay $d=2$}}} \\
\specialrule{0.6pt}{0pt}{0pt}
\textsc{RTC}
& 59.88
& 17.88
& 14.45
& 14.00
& 26.55 \\
\textsc{VLASH}
& \secondbestresult{64.16}
& 21.82
& 20.55
& 34.67
& 35.30 \\
\textsc{WM4VLA}
& 61.55
& \bestresult{38.79}
& \secondbestresult{36.11}
& \secondbestresult{44.67}
& \secondbestresult{45.28} \\
\textsc{WM4VLA+}
& \bestresult{65.71}
& \secondbestresult{34.55}
& \bestresult{40.00}
& \bestresult{47.33}
& \bestresult{46.90} \\
\midrule

\rowcolor{gray!15}
\multicolumn{6}{c}{\textit{\textbf{VLA Inference Delay $d=3$}}} \\
\specialrule{0.6pt}{0pt}{0pt}
\textsc{RTC}
& 56.07
& 15.15
& 6.11
& 17.33
& 23.67 \\
\textsc{VLASH}
& \bestresult{64.76}
& 16.36
& 20.56
& \secondbestresult{38.67}
& 35.09 \\
\textsc{WM4VLA}
& 61.79
& \bestresult{36.66}
& \bestresult{31.67}
& 34.67
& \secondbestresult{41.20} \\
\textsc{WM4VLA+}
& \secondbestresult{62.86}
& \secondbestresult{35.76}
& \secondbestresult{30.56}
& \bestresult{42.00}
& \bestresult{42.79} \\
\midrule

\rowcolor{gray!15}
\multicolumn{6}{c}{\textit{\textbf{VLA Inference Delay $d=4$}}} \\
\specialrule{0.6pt}{0pt}{0pt}
\textsc{RTC}
& 55.83
& 16.97
& 10.42
& 12.00
& 23.80 \\
\textsc{VLASH}
& \secondbestresult{61.79}
& 17.88
& 20.55
& \secondbestresult{41.33}
& 35.39 \\
\textsc{WM4VLA}
& 58.45
& \secondbestresult{32.72}
& \secondbestresult{30.55}
& 40.00
& \secondbestresult{40.43} \\
\textsc{WM4VLA+}
& \bestresult{62.14}
& \bestresult{33.94}
& \bestresult{35.56}
& \bestresult{44.00}
& \bestresult{43.91} \\

\specialrule{1.2pt}{0pt}{0pt}
\end{tabular}%
}
\caption{Meta-World success (\%) with GR00T-N1.6 as the VLA under the
10-trial-per-task protocol. Group headers give the VLA inference delay. The
macro average is the unweighted mean over four difficulty groups, and
Base policy (no delay) denotes the same Meta-World-adapted GR00T-N1.6
policy evaluated without injected delay.
\rankingnote}
\label{tab:gr00t_result}
\end{table}

Table~\ref{tab:gr00t_result} compares \textsc{RTC}, \textsc{VLASH},
\textsc{WM4VLA}, and \textsc{WM4VLA+} with GR00T-N1.6 as the VLA, with
results averaged over seeds $0,1,2$. Across all tested delays, the two
\textsc{WM4VLA} variants occupy the top two positions in macro average, with
\textsc{WM4VLA+} ranking first and \textsc{WM4VLA} second, followed by
\textsc{VLASH} and \textsc{RTC}. Across $d=1$--$4$, \textsc{WM4VLA+} reaches
$42.79\%$--$46.90\%$ macro success, compared with $31.86\%$--$35.39\%$ for
\textsc{VLASH} and $40.43\%$--$46.22\%$ for frozen \textsc{WM4VLA}, with the
largest adaptation gain at $d=4$. Together with the $\pi_{0.5}$ results, these
comparisons confirm that adaptation complements execution-time forecasting and
that the forecast-then-act scheduling principle transfers across
architecturally distinct VLA backbones.

\section{World-Model Design Analysis}
\label{sec:ablation_analysis}

Execution-aligned scheduling depends on both the forecast horizon, which fixes
when the next action chunk begins, and the committed action prefix, which
specifies what the controller executes before that boundary. Below, we analyze
multi-horizon training, action and horizon conditioning, action-prefix
formulations, visual-forecast isolation, foresight baselines, and the
relationship between world-model fidelity and downstream VLA performance.

\subsection{Multi-Horizon Forecasting}
\label{sec:multi_horizon_analysis}

Multi-horizon training lets one predictor serve every scheduler horizon. We
compare this shared model against six horizon-specific models under a matched
per-horizon data budget and track its convergence over training.

\paragraph{Per-Horizon Breakdown.}
Table~\ref{tab:mixed_vs_single} reports per-horizon PSNR and SSIM under the
matched data budget. The shared model outperforms the dedicated models on both
metrics at every horizon, showing that joint training improves both short-range
fidelity and long-range coverage.

\begin{table}[!ht]
\centering
\small
\setlength{\tabcolsep}{5pt}
\renewcommand{\arraystretch}{1.10}

\resizebox{\columnwidth}{!}{%
\begin{tabular}{@{}ccccc}
\toprule
& \multicolumn{2}{c}{\textbf{PSNR} ($\uparrow$)}
& \multicolumn{2}{c}{\textbf{SSIM} ($\uparrow$)} \\
\cmidrule(lr){2-3}
\cmidrule(lr){4-5}
\textbf{Forecast Horizon}
& \textbf{Multi-horizon}
& \textbf{Horizon-specific}
& \textbf{Multi-horizon}
& \textbf{Horizon-specific} \\
\midrule
$h=1$ & \bestresult{38.4753} & 36.7360
      & \bestresult{0.9832} & 0.9796 \\
$h=2$ & \bestresult{37.8439} & 36.1040
      & \bestresult{0.9820} & 0.9771 \\
$h=3$ & \bestresult{37.3862} & 34.5991
      & \bestresult{0.9809} & 0.9734 \\
$h=4$ & \bestresult{36.9518} & 34.5207
      & \bestresult{0.9796} & 0.9702 \\
$h=5$ & \bestresult{36.5775} & 34.2675
      & \bestresult{0.9785} & 0.9714 \\
$h=6$ & \bestresult{36.1238} & 33.3191
      & \bestresult{0.9771} & 0.9677 \\
\bottomrule
\end{tabular}%
}
\caption{Multi-horizon training versus a separate horizon-specific model at
each forecast horizon $h$. \pairwisenote}
\label{tab:mixed_vs_single}
\end{table}

\begin{figure}[!ht]
    \centering
    \includegraphics[width=\columnwidth]{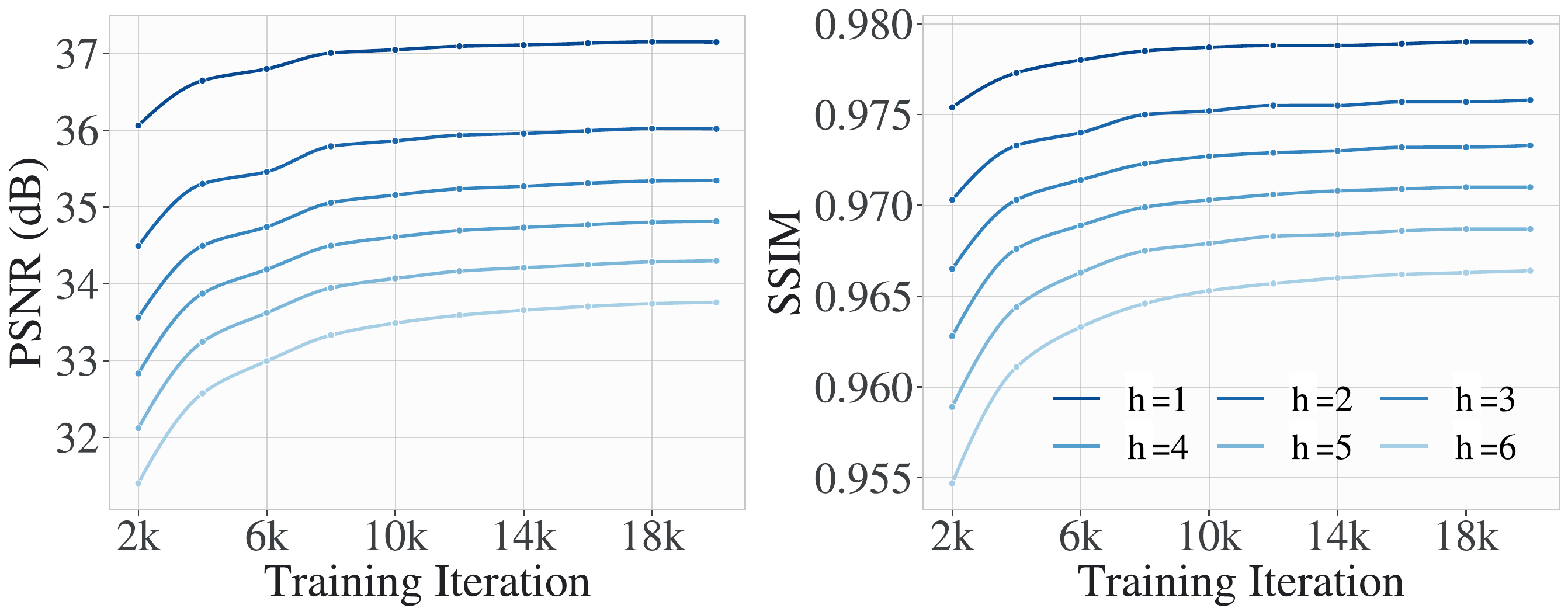}
    \caption{World-model forecast quality over training for forecast horizons
    $h\in\{1,\ldots,6\}$.}
    \label{fig:wm_checkpoint_scaling}
\end{figure}

\paragraph{Training Convergence across Forecast Horizons.}
Figure~\ref{fig:wm_checkpoint_scaling} tracks the multi-horizon teacher model over
training. PSNR and SSIM improve at all six horizons, so the shared model learns
short- and long-range forecasts concurrently, although longer-range prediction
remains consistently harder.

\subsection{Ablations on Action Conditioning}
\label{sec:action_conditioning_result}

Action conditioning makes each forecast specific to the planned robot motion.
We isolate its effect by removing only action tokens from cross-attention while
keeping the source image, task text, and horizon conditioning fixed.

\paragraph{Effect of Action Conditioning.}
  In Table~\ref{tab:action_condition_ablation}, removing action tokens lowers
  PSNR by $5.60$--$9.91\,\mathrm{dB}$ and SSIM by $0.0213$--$0.0529$ at every
  horizon. Both gaps are narrowest at the intermediate horizon $h=3$ and widen
  toward either end of the range, with the largest SSIM gap at the longest
  horizon $h=6$. Without action information, the same observation can
  correspond to multiple possible futures, forcing the model to average over
  incompatible dynamics.
\begin{table}[!ht]
\centering
\small
\setlength{\tabcolsep}{5pt}
\renewcommand{\arraystretch}{1.10}

\resizebox{\columnwidth}{!}{%
\begin{tabular}{@{}ccccc}
\toprule
& \multicolumn{2}{c}{\textbf{PSNR} ($\uparrow$)}
& \multicolumn{2}{c}{\textbf{SSIM} ($\uparrow$)} \\
\cmidrule(lr){2-3}
\cmidrule(lr){4-5}
\textbf{Forecast Horizon}
& \textbf{w/ Action}
& \textbf{w/o Action}
& \textbf{w/ Action}
& \textbf{w/o Action} \\
\midrule
$h=1$ & \bestresult{38.4753} & 28.5667
      & \bestresult{0.9832} & 0.9364 \\
$h=2$ & \bestresult{37.8439} & 30.5036
      & \bestresult{0.9820} & 0.9512 \\
$h=3$ & \bestresult{37.3862} & 31.7842
      & \bestresult{0.9809} & 0.9596 \\
$h=4$ & \bestresult{36.9518} & 31.1154
      & \bestresult{0.9796} & 0.9554 \\
$h=5$ & \bestresult{36.5775} & 28.9440
      & \bestresult{0.9785} & 0.9405 \\
$h=6$ & \bestresult{36.1238} & 26.9461
      & \bestresult{0.9771} & 0.9242 \\
\midrule
\textbf{Avg.}
& \bestresult{37.2264} & 29.6434
& \bestresult{0.9802} & 0.9446 \\
\bottomrule
\end{tabular}%
}
\caption{Forecast quality with and without action conditioning across different
forecast horizons. \pairwisenote}
\label{tab:action_condition_ablation}
\end{table}

\subsection{Ablations on Explicit Horizon Embedding}
\label{sec:horizon_conditioning_result}

We ablate the explicit horizon embedding while keeping all other conditioning
fixed. In Table~\ref{tab:horizon_condition_ablation}, explicit horizon
conditioning improves every evaluated horizon, raising PSNR by
$0.20$--$1.13\,\mathrm{dB}$ and SSIM by $0.0004$--$0.0039$.

\begin{table}[!ht]
\centering
\small
\setlength{\tabcolsep}{5pt}
\renewcommand{\arraystretch}{1.10}

\resizebox{\columnwidth}{!}{%
\begin{tabular}{@{}ccccc}
\toprule
& \multicolumn{2}{c}{\textbf{PSNR} ($\uparrow$)}
& \multicolumn{2}{c}{\textbf{SSIM} ($\uparrow$)} \\
\cmidrule(lr){2-3}
\cmidrule(lr){4-5}
\textbf{Forecast Horizon}
& \textbf{w/ Horizon}
& \textbf{w/o Horizon}
& \textbf{w/ Horizon}
& \textbf{w/o Horizon} \\
\midrule
$h=1$ & \bestresult{38.4753} & 38.2724
      & \bestresult{0.9832} & 0.9828 \\
$h=2$ & \bestresult{37.8439} & 37.2938
      & \bestresult{0.9820} & 0.9805 \\
$h=3$ & \bestresult{37.3862} & 36.5087
      & \bestresult{0.9809} & 0.9782 \\
$h=4$ & \bestresult{36.9518} & 35.9510
      & \bestresult{0.9796} & 0.9763 \\
$h=5$ & \bestresult{36.5775} & 35.4984
      & \bestresult{0.9785} & 0.9748 \\
$h=6$ & \bestresult{36.1238} & 34.9906
      & \bestresult{0.9771} & 0.9732 \\
\midrule
\textbf{Avg.}
& \bestresult{37.2264} & 36.4192
& \bestresult{0.9802} & 0.9776 \\
\bottomrule
\end{tabular}%
}
\caption{Forecast quality with and without horizon conditioning across different
forecast horizons. \pairwisenote}
\label{tab:horizon_condition_ablation}
\end{table}

\subsection{Action-Conditioning Designs}
\label{sec:action_conditioning_analysis}

\paragraph{Conditioning Designs.}
We compare two ways to represent the committed action prefix. The default
\emph{Masked} design predicts one requested horizon per forward pass, storing
its prefix in six fixed slots and masking unused slots. The alternative
\emph{Causal} design feeds the complete sequence $[a_1,\ldots,a_6]$ and
predicts all six horizon-specific futures $[F_1,\ldots,F_6]$ in one forward
pass alongside the source observation $O$, with each $F_h$ self-attending only
to $O$ and itself and cross-attending causally to the task text and
$a_{1:h}$~\cite{fastlewm}. Causal shares the action encoder and horizon
modulation with Masked while avoiding padded slots, changing both the output
layout and cross-attention normalization.

Table~\ref{tab:action_conditioning} shows that Masked outperforms Causal at
every horizon on both PSNR and SSIM, raising mean PSNR from $33.0801$ to
$37.2264\,\mathrm{dB}$ and mean SSIM from $0.9656$ to $0.9802$. The PSNR margin
widens from $2.8100\,\mathrm{dB}$ at $h=1$ to $5.0791\,\mathrm{dB}$ at $h=6$,
and the SSIM margin grows from $0.0067$ to $0.0219$, showing that single-target
Masked prediction achieves substantially stronger fidelity, especially at longer
horizons.

\begin{figure}[!ht]
    \centering
    \includegraphics[width=\columnwidth]{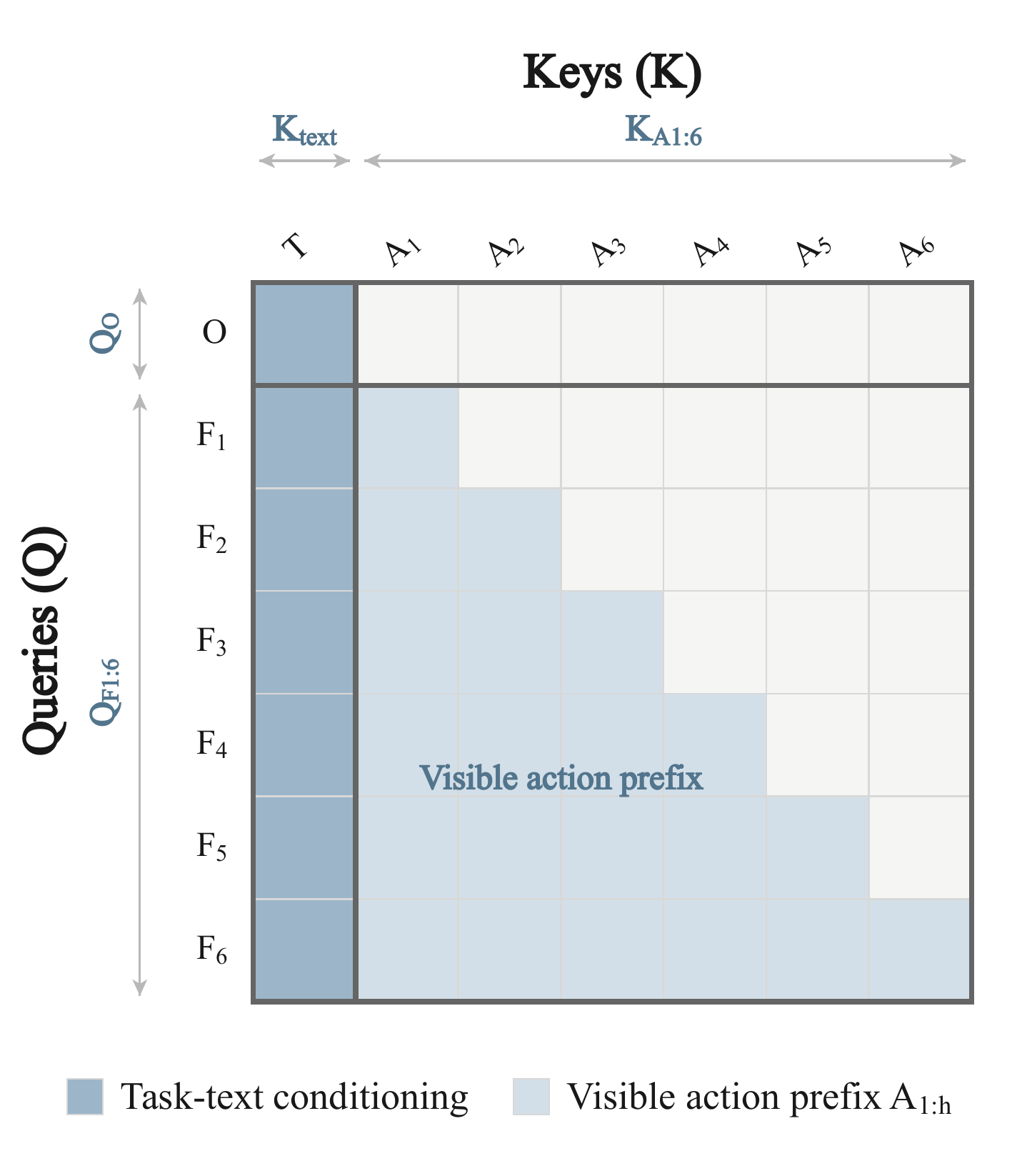}
    \caption{Causal action-prefix cross-attention mask.
Rows denote visual queries $[O,F_1,\ldots,F_6]$ and columns denote task-text
and action keys $[\mathrm{T},A_1,\ldots,A_6]$. The observation query $O$
attends only to task text, each future query $F_h$ attends to task text and
$A_{1:h}$, and later keys $A_{h+1:6}$ are masked with $-\infty$ to predict all
six horizons causally in one pass.}
    \label{fig:k6_cross_atten}
\end{figure}

\begin{table}[!ht]
\centering
\small
\setlength{\tabcolsep}{5pt}
\renewcommand{\arraystretch}{1.10}

\resizebox{\columnwidth}{!}{%
\begin{tabular}{@{}ccccc}
\toprule
& \multicolumn{2}{c}{\textbf{PSNR} ($\uparrow$)}
& \multicolumn{2}{c}{\textbf{SSIM} ($\uparrow$)} \\
\cmidrule(lr){2-3}
\cmidrule(lr){4-5}
\textbf{Forecast Horizon}
& \textbf{Masked}
& \textbf{Causal}
& \textbf{Masked}
& \textbf{Causal} \\
\midrule
$h=1$ & \bestresult{38.4753} & 35.6653
      & \bestresult{0.9832} & 0.9765 \\
$h=2$ & \bestresult{37.8439} & 34.4866
      & \bestresult{0.9820} & 0.9725 \\
$h=3$ & \bestresult{37.3862} & 33.0513
      & \bestresult{0.9809} & 0.9664 \\
$h=4$ & \bestresult{36.9518} & 32.4207
      & \bestresult{0.9796} & 0.9631 \\
$h=5$ & \bestresult{36.5775} & 31.8120
      & \bestresult{0.9785} & 0.9597 \\
$h=6$ & \bestresult{36.1238} & 31.0447
      & \bestresult{0.9771} & 0.9552 \\
\midrule
\textbf{Avg.}
& \bestresult{37.2264} & 33.0801
& \bestresult{0.9802} & 0.9656 \\
\bottomrule
\end{tabular}%
}
\caption{Forecast quality for the single-target Masked and multi-target Causal conditioning designs across different forecast horizons. \pairwisenote}
\label{tab:action_conditioning}
\end{table}

\paragraph{Downstream Policy Performance.}
We next examine whether the forecast-quality difference translates into control
performance. This comparison uses the adapted VLA throughout.
Table~\ref{tab:causal_conditioning_result} shows that Masked achieves a higher
macro average at every delay and raises the across-delay macro success rate
from $54.16\%$ to $63.78\%$. It also outperforms Causal in 13 of the 16
delay--difficulty pairs, with its largest difficulty-wise average improvement
on Very Hard tasks, rising from $40.00\%$ to $55.00\%$. Thus, the
forecast-fidelity advantage of Masked consistently carries over to downstream
policy execution.

\begin{table}[!ht]
\centering
\small
\setlength{\tabcolsep}{4.0pt}
\renewcommand{\arraystretch}{1.02}

\resizebox{\columnwidth}{!}{%
\begin{tabular}{clccccc}
\specialrule{1.2pt}{0pt}{0pt}
\textbf{$d$} & \textbf{Design} & \textbf{Easy} & \textbf{Med.} &
\textbf{Hard} & \textbf{V. Hard} & \textbf{Macro Avg.} \\
\specialrule{0.9pt}{0pt}{0pt}

\multirow{2}{*}{$1$} & Masked & \bestresult{79.64} & 56.36 &
                         \bestresult{71.67} & \bestresult{48.00} &
                         \bestresult{63.92} \\
                       & Causal & 73.21 & \bestresult{57.27} & 60.00 &
                         36.00 & 56.62 \\
\addlinespace[1pt]
\multirow{2}{*}{$2$} & Masked & \bestresult{75.71} &
                         \bestresult{61.82} & \bestresult{75.00} &
                         \bestresult{66.00} & \bestresult{69.63} \\
                       & Causal & 71.79 & 55.45 & 51.67 & 38.00 & 54.23 \\
\addlinespace[1pt]
\multirow{2}{*}{$3$} & Masked & 72.50 & \bestresult{50.91} &
                         \bestresult{65.00} & \bestresult{60.00} &
                         \bestresult{62.10} \\
                       & Causal & \bestresult{74.64} & 32.73 & 60.00 &
                         42.00 & 52.34 \\
\addlinespace[1pt]
\multirow{2}{*}{$4$} & Masked & \bestresult{70.71} &
                         \bestresult{54.55} & \bestresult{66.67} &
                         \bestresult{46.00} & \bestresult{59.48} \\
                       & Causal & 66.79 & 36.36 & \bestresult{66.67} &
                         44.00 & 53.45 \\
\addlinespace[1pt]
\multirow{2}{*}{Avg.} & Masked & \bestresult{74.64} &
                          \bestresult{55.91} & \bestresult{69.59} &
                          \bestresult{55.00} & \bestresult{63.78} \\
                        & Causal & 71.61 & 45.45 & 59.59 & 40.00 & 54.16 \\

\specialrule{1.2pt}{0pt}{0pt}
\end{tabular}%
}
\caption{Meta-World success (\%) of the adapted VLA when using Masked or Causal action conditioning at four inference delays. Each two-row group compares the designs under a fixed inference delay. \pairwisenote{} \avgnote}
\label{tab:causal_conditioning_result}
\end{table}

Masked also predicts only the single horizon requested by the scheduler,
matching our acceleration pipeline in Table~\ref{tab:acceleration_ablation},
whereas Causal denoises all six futures despite consuming only one. We adopt
Masked across our main experiments.

\subsection{Isolating Visual Forecasting}
\label{sec:forecast_isolation}

To isolate the effect of execution-time visual forecasting, we hold the frozen
policy, execution horizon, and scheduler fixed and vary only the observation
passed to the VLA. Under the stale baseline, the policy receives the delayed
observation $o_{t-h}$ from when forecasting begins. Under \textsc{WM4VLA}, it
receives the forecast $\hat{o}_t$. Under the oracle upper bound, the simulator
rolls the committed action prefix forward by $h$ steps from a saved state to
render the true future observation $o_t$ before restoring the simulator state.

Table~\ref{tab:forecast_isolation} summarizes the results on Meta-World and
Kinetix. On Meta-World MT50 averaged over $d=1$--$4$, replacing stale images
with \textsc{WM4VLA} forecasts raises macro success from $47.56\%$ to
$55.91\%$, compared with $60.53\%$ for oracle future images, recovering
$64.4\%$ of the oracle gain. On Kinetix at $d_{\pi}=8$ averaged over
$d_{\mathrm{WM}}=1$--$4$, forecasts raise the solve rate from $12.05\%$ with
stale states to $66.80\%$ against $87.59\%$ with oracle states. These controls
confirm that temporal alignment of the visual input accounts for a major share
of the improvement.

\begin{table}[!ht]
\centering
\small
\setlength{\tabcolsep}{4.5pt}
\renewcommand{\arraystretch}{1.06}
\begin{tabular}{@{}lccc@{}}
\toprule
\textbf{Benchmark / Setting}
& \textbf{Stale}
& \textbf{Forecast}
& \textbf{Oracle} \\
\midrule
Meta-World MT50 ($d=1$--$4$ macro) & 47.56 & 55.91 & 60.53 \\
Kinetix ($d_{\pi}=8$, $d_{\mathrm{WM}}=1$--$4$) & 12.05 & 66.80 & 87.59 \\
\bottomrule
\end{tabular}
\caption{Controlled observation-isolation results (\%) with fixed frozen policy,
schedule, and execution horizon, varying only between the stale input, the
\textsc{WM4VLA} forecast, and the oracle future frame.}
\label{tab:forecast_isolation}
\end{table}

\subsection{Comparison with Visual-Foresight Baselines}
\label{sec:foresight_baselines}

We also compare \textsc{WM4VLA+} against recent visual-foresight approaches for
delayed execution using the same $\pi_{0.5}$ VLA backbone on Meta-World MT50
averaged over inference delays $d=1$--$4$, accounting for forecasting overhead.
Table~\ref{tab:foresight_baselines} reports the across-delay macro success
rates. \textsc{WM4VLA+} achieves $63.17\%$, outperforming F2F-AP~\citep{f2fap}
at $58.92\%$, AHEAD~\citep{ahead} at $34.39\%$, and
EagleVLA~\citep{jetsonpi} at $31.06\%$. Unlike methods relying on
policy-specific latent features, \textsc{WM4VLA+} supplies execution-aligned
RGB forecasts directly to the VLA and adapts it to predicted frames.

\begin{table}[!ht]
\centering
\small
\setlength{\tabcolsep}{8pt}
\renewcommand{\arraystretch}{1.06}
\begin{tabular}{lc}
\toprule
\textbf{Method} & \textbf{Macro Avg. (\%)} \\
\midrule
EagleVLA~\citep{jetsonpi} & 31.06 \\
AHEAD~\citep{ahead} & 34.39 \\
F2F-AP~\citep{f2fap} & \secondbestresult{58.92} \\
\textsc{WM4VLA+} & \bestresult{63.17} \\
\bottomrule
\end{tabular}
\caption{Visual-foresight baselines on Meta-World MT50 with the $\pi_{0.5}$
backbone, reporting macro success averaged over $d=1$--$4$ with forecasting
cost included. \rankingnote}
\label{tab:foresight_baselines}
\end{table}

\subsection{World-Model Quality and Downstream Performance}
\label{app:wm_vla_correlation}

To examine how world-model quality relates to downstream policy performance, we
evaluate five teacher checkpoints trained for 4,000, 8,000, 12,000, 16,000, and
20,000 updates. For each checkpoint, we pair mean PSNR over horizons $h=1$--$6$
with Meta-World VLA macro success averaged over delays $d=1$--$4$.

\begin{figure}[!ht]
    \centering
    \includegraphics[width=0.92\columnwidth]{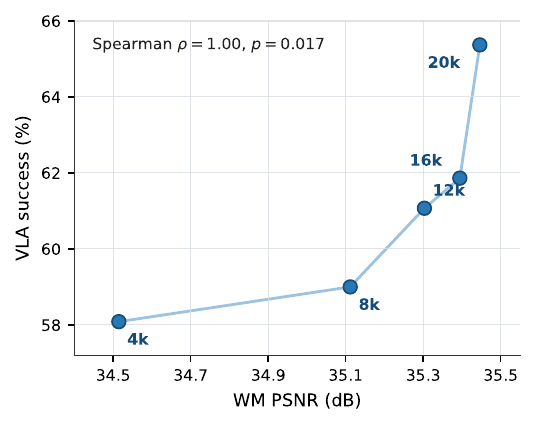}
    \caption{Relationship between teacher world-model quality and downstream
    VLA performance across five teacher checkpoints. World-model quality is
    measured by PSNR averaged over horizons $h=1$--$6$, and VLA performance is
    measured by macro success rate averaged over delays $d=1$--$4$ (Spearman
    $\rho=1.00$, exact two-sided $p=0.017$).}
    \label{fig:wm_vla_correlation}
\end{figure}

As shown in Figure~\ref{fig:wm_vla_correlation}, world-model quality and
downstream task success increase monotonically. From 4,000 to 20,000 updates,
mean PSNR over $h=1$--$6$ rises from $34.51$ to $35.45\,\mathrm{dB}$ while mean
VLA success over $d=1$--$4$ rises from $58.09\%$ to $65.37\%$. Both metrics
induce the exact same checkpoint ranking, yielding Spearman $\rho=1.00$ with
exact two-sided $p=0.017$, confirming that higher forecast fidelity consistently
translates into stronger downstream control.

\section{Statistical Analysis}
\label{app:metaworld_statistics}

\subsection{Multi-Seed Evaluation}
\label{app:metaworld_multiseed}

We repeat the evaluation of \textsc{WM4VLA} and \textsc{WM4VLA+} using three
independent evaluation seeds ($0$, $1$, and $2$).
Table~\ref{tab:metaworld_multiseed} reports the mean and sample standard
deviation across seeds. \textsc{WM4VLA+} leads at every latency by margins exceeding the seed-level
standard deviation of either method, confirming consistent ordering across
seeds. Variability concentrates in Hard and Very Hard, which contain only 6 and 5
tasks.

\begin{table*}[t]
\centering

\begin{minipage}{0.90\textwidth}
\centering
\footnotesize
\setlength{\tabcolsep}{2pt}
\renewcommand{\arraystretch}{1.12}

\begin{tabular*}{\linewidth}{@{\extracolsep{\fill}}llccccc@{}}
\toprule
\textbf{Method} &
\textbf{Delay} &
\textbf{Easy} &
\textbf{Medium} &
\textbf{Hard} &
\textbf{Very Hard} &
\textbf{Macro Avg.} \\
\midrule

\textsc{WM4VLA}
& $d=1$
& $73.09 \pm 0.54$
& $55.76 \pm 1.89$
& $58.89 \pm 5.36$
& $48.00 \pm 2.00$
& $58.93 \pm 1.32$ \\

\textsc{WM4VLA}
& $d=2$
& $73.79 \pm 1.12$
& $54.85 \pm 5.01$
& $54.44 \pm 6.31$
& $43.33 \pm 9.87$
& $56.61 \pm 4.22$ \\

\textsc{WM4VLA}
& $d=3$
& $67.14 \pm 0.36$
& $41.82 \pm 3.28$
& $62.78 \pm 9.18$
& $49.33 \pm 9.87$
& $55.27 \pm 0.76$ \\

\textsc{WM4VLA}
& $d=4$
& $68.57 \pm 0.36$
& $46.36 \pm 3.28$
& $51.67 \pm 1.67$
& $44.67 \pm 6.11$
& $52.82 \pm 0.58$ \\

\midrule

\textsc{WM4VLA+}
& $d=1$
& $77.98 \pm 1.61$
& $58.48 \pm 3.68$
& $74.44 \pm 3.47$
& $57.33 \pm 8.08$
& $67.06 \pm 2.74$ \\

\textsc{WM4VLA+}
& $d=2$
& $75.00 \pm 0.62$
& $61.82 \pm 0.91$
& $67.78 \pm 6.73$
& $58.00 \pm 7.21$
& $65.65 \pm 3.56$ \\

\textsc{WM4VLA+}
& $d=3$
& $71.55 \pm 1.35$
& $51.52 \pm 5.48$
& $65.56 \pm 4.19$
& $55.33 \pm 4.16$
& $60.99 \pm 2.61$ \\

\textsc{WM4VLA+}
& $d=4$
& $72.74 \pm 1.84$
& $51.52 \pm 5.25$
& $65.56 \pm 1.93$
& $46.00 \pm 6.00$
& $58.95 \pm 2.13$ \\

\bottomrule
\end{tabular*}
\caption{Multi-seed Meta-World success rates (\%). Each entry reports
mean $\pm$ sample standard deviation over three evaluation seeds
($0$, $1$, and $2$). Macro Avg. is the unweighted mean over the four
difficulty groups.}
\label{tab:metaworld_multiseed}
\end{minipage}

\end{table*}

\subsection{Task-Level Significance Test}
\label{app:metaworld_significance}

\paragraph{Statistical protocol.}
We treat each of the 50 Meta-World tasks as one paired unit. For each method
and task, we average success rates across all four delays and three evaluation
seeds, compute paired differences between \textsc{WM4VLA+} and \textsc{WM4VLA},
and run a two-sided Wilcoxon signed-rank test discarding zero differences. We
report the matched-pairs rank-biserial correlation $r_{\mathrm{rb}}$ and a 95\%
bootstrap confidence interval over 100,000 resamples.

\paragraph{Main result.}
In Table~\ref{tab:metaworld_significance}, \textsc{WM4VLA+} raises task-averaged
success from $61.97\%$ to $67.52\%$, a mean paired gain of $+5.55\%$ with a
95\% bootstrap confidence interval of $[2.53\%, 8.72\%]$. The Wilcoxon test
gives $W=153.0$ and $p<0.001$, with a large task-level effect size of
$r_{\mathrm{rb}}=0.608$. Unlike the difficulty-balanced macro averages reported
elsewhere, this task-level test weights all 50 tasks equally.

\begin{table}[t]
\centering
\scriptsize
\setlength{\tabcolsep}{0pt}
\renewcommand{\arraystretch}{1.12}
\begin{tabular*}{\linewidth}{@{\extracolsep{\fill}}ccccccc@{}}
\toprule
\textbf{\textsc{WM4VLA}}
& \textbf{\textsc{WM4VLA+}}
& $\boldsymbol{\Delta}$
& \textbf{95\% CI}
& $\boldsymbol{W}$
& $\boldsymbol{p}$
& $\boldsymbol{r_{\mathrm{rb}}}$ \\
\midrule
$61.97$
& $67.52$
& $+5.55$
& $[2.53,\,8.72]$
& $153.0$
& $<0.001$
& $0.608$ \\
\bottomrule
\end{tabular*}
\caption{Task-level comparison of \textsc{WM4VLA+} versus \textsc{WM4VLA} on
Meta-World MT50 (success rate, \%). Per-task rates average across four delays
and three seeds. $\Delta$ is the mean paired gain, the 95\% CI uses 100,000
bootstrap resamples, and $p$ uses a two-sided Wilcoxon test over $n=50$ tasks.}
\label{tab:metaworld_significance}
\end{table}

\subsection{Per-Seed Sensitivity Analysis}
\label{app:metaworld_seed_sensitivity}

Repeating the paired comparison separately for seeds $0$, $1$, and $2$ yields
positive task-level gains on every seed, ranging from $+4.20\%$ to $+6.80\%$ in
Table~\ref{tab:metaworld_seed_sensitivity}, confirming consistency across
evaluation seeds.

\begin{table}[t]
\centering
\small
\setlength{\tabcolsep}{7pt}
\renewcommand{\arraystretch}{1.10}

\begin{tabular}{@{}ccc@{}}
\toprule
\textbf{Evaluation seed}
& \textbf{Paired difference (\%)}
& $\boldsymbol{p}$ \\
\midrule
$0$ & $+5.65$ & $0.0139$ \\
$1$ & $+6.80$ & $<0.001$ \\
$2$ & $+4.20$ & $0.0191$ \\
\bottomrule
\end{tabular}
\caption{Per-seed paired comparison of \textsc{WM4VLA+} versus \textsc{WM4VLA},
reporting mean success-rate gain and two-sided Wilcoxon $p$-value for each
evaluation seed.}
\label{tab:metaworld_seed_sensitivity}
\end{table}

\section{Experimental Protocols}
\label{app:experimental_protocols}

\subsection{Kinetix}
\label{app:kinetix_details}

Kinetix exposes low-dimensional physical state rather than pixels, so the
world model predicts the state observation instead of RGB, while the
execution-aligned inference of Eq.~\eqref{eq:execution_aligned_inference} is
otherwise unchanged. Throughout, $h$ denotes the forecast horizon, $d_{\pi}$
the policy delay, and $d_{\mathrm{WM}}$ the world-model delay, all measured in
control steps.

\paragraph{World-Model Training.}
A starting point is valid when the action prefix does not cross an episode
boundary. For every valid expert transition, the world model receives the
current observation $o_t$, the action prefix $a_{t:t+h-1}$, and the forecast
horizon $h$. During each epoch, the horizon is sampled independently for every
example and normalized following Eq.~\eqref{eq:normalized_horizon},
\begin{equation}
    h \sim \mathcal{U}(\mathcal{F}_{\mathrm{WM}}),
    \quad
    \mathcal{F}_{\mathrm{WM}}=\{1,\ldots,12\},
    \quad
    D=12.
\end{equation}

Observations and actions are normalized using statistics computed from up to
one million valid expert transitions. Let $\bar{o}$ and $\bar{a}$ denote the
normalized observation and action, respectively. The training objective is
\begin{equation}
\begin{aligned}
    \mathcal{L}_{\mathrm{WM}}
    &= \mathbb{E}\!\left[
    \frac{
    \bigl\|m_{\mathrm{env}}\odot\bigl(\hat{\bar{o}}_{t+h}-\bar{o}_{t+h}\bigr)\bigr\|_2^2
    }{
    \|m_{\mathrm{env}}\|_1
    }
    \right],
    \\
    \hat{\bar{o}}_{t+h}
    &= \mathcal{W}_{\phi}(\bar{o}_t,\bar{a}_{t:t+h-1},\bar h),
\end{aligned}
\end{equation}
where $m_{\mathrm{env}}=1-m_{\mathrm{robot}}$ masks out robot state dimensions.

Each action is concatenated with a validity indicator and projected into a
latent representation. Learned positional embeddings preserve the ordering
of the action prefix. Two temporal MLP-Mixer blocks exchange information
across action slots, after which masked attention pooling produces a
fixed-dimensional prefix representation. The encoded horizon is added to this
representation, concatenated with the current observation, and processed by
a four-layer MLP with a hidden dimension of 512.

The world model is trained for 55 epochs with a batch size of 4096, using
AdamW with a learning rate of $3\times10^{-4}$, weight decay of $10^{-4}$,
and global gradient clipping at 10. Five percent of valid rollout starts are
held out for validation, and we report the model with the lowest validation
loss.

\paragraph{Frozen-Policy Evaluation with \textsc{WM4VLA}.}
\textsc{WM4VLA} reuses the original task-specific behavior-cloning policies
without updating their parameters. Consider a replanning event at time $t$.
Because world-model computation takes $d_{\mathrm{WM}}$ steps, the latest
observation available to the world model is $o_{t-d_{\mathrm{WM}}}$. The
action prefix supplied to the world model contains the $d_{\mathrm{WM}}$
actions already executed since that observation and the $d_{\pi}$ actions
queued during policy inference. The world model therefore predicts the
environment state at time $t+d_{\pi}$ over the forecast horizon
\begin{equation}
    h=d_{\mathrm{WM}}+d_{\pi},
\end{equation}
which is the step-aligned schedule of
Eq.~\eqref{eq:pipeline_delay_constraint}.

The robot-related part of the future observation is obtained by propagating
the queued action prefix from the current robot state, playing the role of
the causally available state $\tilde{s}_t$ in
Eq.~\eqref{eq:execution_aligned_inference}. It is combined with the
world-model environment prediction before being passed to the frozen policy.
During the first $d_{\mathrm{WM}}$ steps, action history is unavailable, so the
policy falls back to $o_t$.

\paragraph{Multi-Horizon Offline Adaptation with \textsc{WM4VLA+}.}
To train \textsc{WM4VLA+}, we generate 200,000 examples per task, resulting in
2.4 million examples in total. Each example draws its horizon uniformly from
$\{0\}\cup\mathcal{F}_{\mathrm{adapt}}$, where
$\mathcal{F}_{\mathrm{adapt}}=\mathcal{F}_{\mathrm{WM}}$ and the additional
value $h=0$ marks a delay-free example that keeps the real observation.
A source transition is valid only when both the action prefix and the target
action chunk remain within the same episode. For $h>0$, the environment state
is predicted from $(o_t,a_{t:t+h-1},\bar h)$, while the robot state is taken
from the expert trajectory at $t+h$. For $h=0$, the original observation $o_t$
is used directly. We write $\tilde{o}_{t+h}$ for the resulting policy input.
The target is an expert action chunk of length $H=16$ beginning at $t+h$,
\begin{equation}
    A_{t+h}
    =
    (a_{t+h},\ldots,a_{t+h+H-1}).
\end{equation}

Each task-specific policy is initialized from the same behavior-cloning
weights used by \textsc{WM4VLA}. The policy is an MLP-Mixer flow-matching model
with a channel dimension of 256, a channel hidden dimension of 512, a token
hidden dimension of 64, and four Mixer blocks. The sampled horizon is not
explicitly provided to the policy.

Given Gaussian noise $\epsilon\sim\mathcal{N}(0,I)$ and flow time
$\tau\sim\mathcal{U}[0,1]$, we construct
\begin{equation}
    x_\tau=(1-\tau)\epsilon+\tau A
\end{equation}
and optimize
\begin{equation}
    \mathcal{L}_{\mathrm{FM}}
    =
    \mathbb{E}\left[
    \left\|
    v_\theta(x_\tau,\tilde{o}_{t+h},\tau)
    -(A-\epsilon)
    \right\|_2^2
    \right].
\end{equation}
We fine-tune for 32 epochs with per-task batch size 256, AdamW at learning rate
$10^{-4}$ and weight decay $10^{-2}$, 200 warm-up steps, and gradient clipping
at 10.

\paragraph{Latency-Aware Execution.}
The policy produces an action chunk of length $H=16$. At each replanning
event, $d_{\pi}$ actions from the previously generated chunk remain queued.
For an execution horizon $s$, the agent executes these queued actions followed
by the first $s-d_{\pi}$ new actions, subject to
\begin{equation}
    \max(1,d_{\pi})
    \leq s
    \leq
    \min(H-d_{\pi},8).
\end{equation}
The remaining new actions are shifted forward to form the queued prefix for
the next replanning event. Action chunks are sampled by drawing an initial
Gaussian action sequence and integrating the learned flow field using five
Euler steps.

\paragraph{Metrics and Aggregation.}
Within each of the 2,048 parallel evaluation environments we score only the
first completed episode, so every environment contributes exactly one binary
solved indicator regardless of how quickly it terminates.

The execution-horizon plots report the solve rate as a function of $s$,
grouped by policy latency. The latency plots use the dynamic execution rule
$s=\max(d_{\pi},1)$. Cross-method execution-horizon comparisons fix the policy
latency to one step. Baseline delay and \textsc{WM4VLA} policy delay share the horizontal axis, with
$d_{\mathrm{WM}}$ reported separately.

\paragraph{Experiment Hardware.}
Kinetix experiments are conducted on NVIDIA RTX 4090 GPUs (24\,GB each) with two Intel Xeon Platinum 8563C CPUs. The server runs Ubuntu 24.04.3 LTS and uses Python 3.13.5, JAX 0.4.35, Flax 0.10.2, CUDA 12.8, and cuDNN 9.7.

\subsection{Meta-World}
\label{app:metaworld_protocol}

\paragraph{Tasks and Aggregation.}
The difficulty partition contains 28 Easy, 11 Medium, 6 Hard, and 5 Very Hard
tasks. For seeds $0,1,2$, we evaluate each task over 10 trials and average
success rates across seeds.

\paragraph{Policies and Baselines.}
The delay-free reference row, labeled \emph{Pretrained (no delay)} in the main
results, evaluates the same Meta-World-adapted $\pi_{0.5}$ policy used in
the delayed frozen-policy comparisons, but without injected delay. The policy
is implemented with OpenPI,\footnote{\url{https://github.com/Physical-Intelligence/openpi}}
the open-source repository of Physical Intelligence for its $\pi$-series robot
policies. Within the frozen-policy group, Naive Async plans from the stale
observation and RTC additionally inpaints the uncommitted action-chunk tail.
Within the adapted-policy group, each method is retrained on the inputs it will
encounter at deployment, with Training-Time RTC and REMAC trained on continued
action prefixes, VLASH on propagated proprioceptive states, and
\textsc{WM4VLA+} on world-model forecasts constructed as described in
Appendix~\ref{app:vla_adaptation_implementation}.

\paragraph{Forecast Horizon from Measured Runtime.}
The forecast horizon is calibrated directly from measured runtime. We
evaluate the VLA delays $d\in\{1,2,3,4\}$ of
Eq.~\eqref{eq:vla_inference_delay}. In our deployment, $\pi_{0.5}$ inference takes
$62.9\,\mathrm{ms}$, while observation upload and action download take
approximately $0.2\,\mathrm{ms}$ and $0.6\,\mathrm{ms}$, respectively, so one
VLA inference cycle takes $\delta_{\mathrm{VLA}}=63.7\,\mathrm{ms}$ against
$\delta_{\mathrm{WM}}=31.3\,\mathrm{ms}$ for one world-model prediction. A
$d$-step VLA delay corresponds to a control period
$\Delta t=\delta_{\mathrm{VLA}}/d$, so $d_{\mathrm{WM}}=\lceil\rho d\rceil$ and
\begin{equation}
\begin{aligned}
\rho &= \frac{\delta_{\mathrm{WM}}}{\delta_{\mathrm{VLA}}} = 0.491, \\
h(d) &= \lceil(1+\rho)d\rceil = \lceil 1.491d\rceil.
\end{aligned}
\label{eq:metaworld_latency_calibration}
\end{equation}
This gives $(d,h)\in\{(1,2),(2,3),(3,5),(4,6)\}$, the tightest feasible horizon
$h=h_{\min}$ of Eq.~\eqref{eq:pipeline_delay_constraint} at every setting.

\paragraph{Forecasted Policy Input.}
Until the required observation and executed-action history is available, we
fall back to the current RGB observation. Afterwards, the world model predicts
the execution-time RGB observation from an earlier image and the intervening
executed actions.

\paragraph{Training Hardware.}
Unless otherwise specified, visual-tokenizer distillation, teacher training,
few-step world-model distillation, and VLA adaptation are conducted on NVIDIA
A100-SXM4-80GB GPUs. All experiments are conducted on Ubuntu 22.04.5 LTS with
Linux kernel 5.15.0. Our software stack uses Python 3.10.19, PyTorch 2.6.0 with CUDA 12.4 and cuDNN
9.1.0, and custom CUDA extensions built with GCC/G++ 11.4.0.

\subsection{Real-World Experiments}
\label{app:real_world_details}

\paragraph{Task and Data.}
The robot observes a tennis ball moving on a conveyor, grasps it, and places
it into a target bowl. The two RGB views come from a fixed frontal Intel
RealSense D435i and a wrist-mounted D435i, and the arm is driven by Cartesian
impedance control.

We collect 200 teleoperated demonstrations containing 69,225 control steps,
with an average duration of 17.31\,s per trajectory. Each demonstration
contains synchronized dual-view RGB observations, robot proprioception, and
Cartesian actions, paired with the instruction ``Place the tennis ball into
the bowl.'' The recorded action consists of end-effector translation,
axis-angle rotation, and a scalar gripper command. During training, axis-angle rotation is converted to a continuous 6D
representation, yielding the 10D action vector
\begin{equation}
    a_t =
    [x_t,y_t,z_t,r_t^{(1)},\ldots,r_t^{(6)},g_t]
    \in \mathbb{R}^{10}.
\end{equation}
Before execution, the predicted action is converted back to the absolute
Cartesian command
$(x,y,z,q_x,q_y,q_z,q_w,g)$ expected by the robot controller.

\paragraph{Model Training.}
The real-world policy is initialized from a public $\pi_{0.5}$ checkpoint
provided through OpenPI and adapted using the dual-view demonstrations. It
predicts an action chunk of length $H=50$, corresponding to 2.5\,s at the
20\,Hz control frequency. We train the policy on 8 NVIDIA A100-80GB GPUs using
FSDP and a global batch size of 96. AdamW is used with a learning rate of
$10^{-5}$, weight decay 0.01, and 500 warm-up steps followed by cosine decay.
We deploy the model obtained after 9,000 optimization steps.

The world model follows the training pipeline of
Appendix~\ref{app:metaworld_forecasting_stack}. Starting from
Cosmos-Predict2.5-2B, we post-train all parameters of the horizon-conditioned
teacher on the dual-view demonstrations to predict both camera views at
$256\times256$ resolution over the forecast horizons
$\mathcal{F}_{\mathrm{WM}}=\{1,\ldots,8\}$, then distill the few-step student
with the distribution-matching component of DMD2~\citep{dmd2}. The deployed
student uses the exponential-moving-average (EMA) weights at 30,000 steps.
World-model training runs on 4 A100-80GB GPUs with FSDP, global batch size 8,
and AdamW at learning rate $10^{-6}$ and weight decay 0.01.

\paragraph{Latency-Aware Execution.}
All methods use the same policy and execute $s=16$ actions before
triggering the next policy request. Sync pauses execution until the next
action chunk becomes available. Naive Async continues executing the previous
chunk for a fixed $d=3$ steps and then begins executing the returned chunk at
its first action, without correcting for staleness. RTC estimates the elapsed steps and applies action inpainting to align the
returned chunk.

\textsc{WM4VLA} follows the same asynchronous execution protocol as the
baselines, with the world model and VLA evaluated serially at each policy
request. From the current observation $o_t$ and the committed action prefix
$a_{t:t+h-1}$, the frozen student $\mathcal{W}_{\phi_S}$ predicts the
observation $\hat{o}_{t+h}$ expected when the new actions begin execution, and
the VLA then plans the chunk $A_{t+h}\in\mathbb{R}^{H\times10}$ from that
forecast and the propagated robot state $\tilde{s}_{t+h}$, as in
Eq.~\eqref{eq:execution_aligned_inference}.
The robot continues executing the previously committed actions while this
forecast-then-act computation is performed. If additional steps elapse before the new chunk arrives, its stale prefix is
skipped at execution.

The horizon is initialized at $h=3$ and subsequently re-estimated online from
the number of 20\,Hz controller ticks between the start of observation
processing and the arrival of the corresponding action chunk, so the estimate
reflects the delay experienced during closed-loop execution. The estimate is
not clamped. When it falls below
the initial three steps, the shorter prefix is handled directly by the masked
action-prefix construction of Eq.~\eqref{eq:masked_action_prefix}. On a single
NVIDIA RTX 4090, the warmed world-model forward pass takes $31.3\,\mathrm{ms}$ in
isolation.

\paragraph{End-to-End Latency Breakdown.}
Table~\ref{tab:real_world_online_latency} measures full deployment latency from
observation preparation through model inference, communication, and action
deserialization.

The serial world-model prediction lengthens the path relative to Sync and
Naive Async, but \textsc{WM4VLA} still runs at less than half the latency of
RTC, whose action inpainting requires a longer denoising trajectory per
request. Controller timing separates the methods more sharply, as Naive Async,
RTC, and \textsc{WM4VLA} miss no deadlines, whereas synchronous execution
misses $27.24\%$ of scheduled 20\,Hz controller slots while waiting for the
next action chunk.
\begin{table}[t]
\centering
\footnotesize
\setlength{\tabcolsep}{3pt}
\renewcommand{\arraystretch}{1.06}
\begin{tabular}{@{}l|cccc@{}}
\toprule
\textbf{Metric}
& \textbf{Sync}
& \makecell{\textbf{Naive}\\\textbf{Async}}
& \textbf{RTC}
& \textbf{\textsc{WM4VLA}} \\
\midrule

\multicolumn{5}{c}{
\textit{\textbf{End-to-End Latency (ms) $\downarrow$}}
} \\
Mean
& 109.33
& 106.08
& 341.18
& 144.71 \\
Median
& 111.91
& 114.53
& 348.12
& 146.05 \\
P95
& 125.20
& 128.85
& 403.19
& 157.74 \\
P99
& 129.75
& 143.80
& 425.77
& 163.28 \\

\midrule
\multicolumn{5}{c}{
\textit{\textbf{Selected Latency Components (ms)}}
} \\
Obs. processing
& 5.54
& 5.27
& 4.20
& 4.53 \\
World model
& --
& --
& --
& 31.30 \\
VLA/backend
& 101.8
& 99.6
& 334.4
& 106.60 \\
Communication
& 1.99
& 1.72
& 2.59
& 2.28 \\

\midrule
\multicolumn{5}{c}{
\textit{\textbf{Observed Controller Timing}}
} \\
Deadline miss (\%)
& 27.24
& 0.00
& 0.00
& 0.00 \\

\bottomrule
\end{tabular}
\caption{End-to-end latency and component breakdown.
End-to-end latency is measured from observation processing to the first
corresponding controller action. Component rows report representative
processing, inference, and communication latency. The controller deadline
is 50\,ms.}
\label{tab:real_world_online_latency}
\end{table}

\paragraph{Evaluation Protocol.}
We evaluate Sync, Naive Async, RTC, and \textsc{WM4VLA} over 50 trials each
using the same robot, policy, conveyor setting, and reset
procedure. A trial is successful only when the robot grasps the moving tennis
ball and places it into the target bowl. Success counts and completion times
are reported in Table~\ref{tab:real_world_success}.

\paragraph{Trajectory Analysis.}
For an executed end-effector position $\mathbf{p}_t$, we measure translation
relative to the initial pose as
\begin{equation}
    e_{\mathrm{trans}}(t)
    =
    \left\|
        \mathbf{p}_t-\mathbf{p}_0
    \right\|_2.
\end{equation}
For normalized orientation quaternions $\mathbf{q}_t$, the
corresponding rotation is measured using the quaternion geodesic angle
\begin{equation}
    e_{\mathrm{rot}}(t)
    =
    2\arccos
    \left(
        \left|
            \mathbf{q}_t^\top\mathbf{q}_0
        \right|
    \right).
\end{equation}
The solid curves in Figure~\ref{fig:real_world_trajectory} show the complete
raw samples from representative successful episodes without smoothing. The
shaded regions show the pointwise 10th--90th percentile over a separately
logged successful-trajectory subset. To form this band, trajectories are resampled onto a common progress axis
within each method without normalizing time across methods, keeping completion
times directly comparable.

\section{Meta-World Training Pipeline}
\label{app:metaworld_forecasting_stack}

\paragraph{Pipeline Overview.}
Training proceeds in the four stages summarized in
Table~\ref{tab:metaworld_pipeline}. Here, LightVAE refers to the public
LightX2V \texttt{lightvaew2\_1}
model,\footnote{\url{https://huggingface.co/lightx2v/Autoencoders}}
which applies 75\% channel pruning to the Wan2.1 VAE while retaining its
16-channel latent space.
The first stage adapts this visual tokenizer to Meta-World observations. A
horizon-conditioned teacher is then post-trained to predict the target
observation directly from the source image and committed action prefix. The
teacher is distilled into the few-step student $\mathcal{W}_{\phi_S}$ using the
distribution-matching objective of DMD2, and the final stage adapts the VLA on
forecasts from this student.

\begin{table}[!t]
\centering
\footnotesize
\setlength{\tabcolsep}{3pt}
\renewcommand{\arraystretch}{1.05}
\begin{tabularx}{\linewidth}{@{}>{\raggedright\arraybackslash}p{0.28\linewidth}>{\raggedright\arraybackslash}p{0.21\linewidth}>{\raggedright\arraybackslash}p{0.24\linewidth}>{\raggedright\arraybackslash}X@{}}
\toprule
\textbf{Stage} & \textbf{Input} & \textbf{Output} & \textbf{Used by} \\
\midrule
LightVAE distillation & Robot videos & Tokenizer & Teacher, student \\
WM teacher & Image, actions, $h$ & Multi-horizon teacher & Distillation \\
Distribution-matching distillation & Frozen teacher & Few-step student & Adaptation, rollout \\
VLA adaptation & Forecasted images & \textsc{WM4VLA+} & Adapted evaluation \\
\bottomrule
\end{tabularx}
\caption{Stages of the Meta-World training pipeline.}
\label{tab:metaworld_pipeline}
\end{table}

\subsection{LightVAE Distillation}
\label{app:lightvae_distillation}

  \paragraph{Dataset and Input Construction.}
  We train LightVAE on Meta-World MT50 stored as Parquet files following the
  LeRobot v2.1 dataset schema,\footnote{\url{https://github.com/huggingface/lerobot}}
  using the single-camera observation
  \texttt{observation.image} and including all task indices.
  The dataset is partitioned at the episode level, with $10\%$ of the episodes
  held out using split seed 0 and the remaining $90\%$ used for training.
  For each valid timestep $t$, we sample a discrete temporal offset
  \begin{equation}
      \ell \sim \mathcal{U}\{0,1,\ldots,8\},
  \end{equation}
  and construct the five-frame pseudo-video
  \begin{equation}
      \begin{aligned}
          \mathbf{x}^{\mathrm{LV}}_{t,\ell}
          &= [I_t,I_{t+\ell},I_{t+\ell},I_{t+\ell},I_{t+\ell}]\\
          &\in [0,1]^{5\times3\times256\times256}.
      \end{aligned}
  \end{equation}
  Unlike the strictly positive forecast horizon $h$, $\ell$ may equal zero.
  Images are converted to RGB, bilinearly resized to $256\times256$, and mapped
  to $[-1,1]$ before VAE encoding.

  \paragraph{Teacher and Student Models.}
  The teacher is the original, unpruned Wan2.1 VAE and remains frozen. The
  student follows the LightX2V \texttt{lightvaew2\_1} architecture, whose
  $0.75$ pruning rate scales the encoder and decoder hidden widths by $0.25$,
  and is initialized from its public pretrained weights.
  Both models encode the input into a posterior mean and log-variance
  $(\boldsymbol{\mu},\log\boldsymbol{\sigma}^{2})$, and reconstruct
  deterministically from the posterior mean.

  \paragraph{Distillation Objective.}
  Let $(\boldsymbol{\mu}_{s},\mathbf{l}_{s})$ and
  $(\boldsymbol{\mu}_{t},\mathbf{l}_{t})$ denote the student and teacher latent
  statistics, respectively, where
  $\mathbf{l}=\log\boldsymbol{\sigma}^{2}$.
  Let $\hat{\mathbf{x}}_{s}$ and $\hat{\mathbf{x}}_{t}$ be their corresponding
  reconstructions. The complete training loss is
  \begin{align}
  \mathcal{L}
  ={}&
  \operatorname{MSE}
      \left(\boldsymbol{\mu}_{s},\boldsymbol{\mu}_{t}\right)
  +0.1\,
  \operatorname{MSE}
      \left(\mathbf{l}_{s},\mathbf{l}_{t}\right)
  \nonumber\\
  &+
  \left\lVert\hat{\mathbf{x}}_{s}-\mathbf{x}\right\rVert_{1}
  +0.1\,
  \operatorname{MSE}
      \left(\hat{\mathbf{x}}_{s},\mathbf{x}\right)
  \nonumber\\
  &+
  0.25\,
  \left\lVert\hat{\mathbf{x}}_{s}-\hat{\mathbf{x}}_{t}\right\rVert_{1}
  +10^{-6}\mathcal{L}_{\mathrm{KL}},
  \label{eq:lightvae_distillation_loss}
  \end{align}
  where
  \begin{equation}
  \mathcal{L}_{\mathrm{KL}}
  =
  -\frac{1}{2}
  \operatorname{mean}
  \left(
  1+\mathbf{l}_{s}
  -\boldsymbol{\mu}_{s}^{2}
  -\exp(\mathbf{l}_{s})
  \right).
  \end{equation}
  All loss terms use mean reduction in float32 precision.

 \begin{table}[!t]
  \centering
  \footnotesize
  \setlength{\tabcolsep}{4pt}
  \renewcommand{\arraystretch}{0.90}
  \begin{tabularx}{\linewidth}{@{}>{\raggedright\arraybackslash}p{0.34\linewidth}>{\raggedright\arraybackslash}X@{}}
  \toprule
  \textbf{Setting} & \textbf{Value} \\
  \midrule
  Dataset & Meta-World MT50 (LeRobot v2.1) \\
  Train / Val Split & $90\%$ / $10\%$ \\
  Input Resolution & $256\times256$ \\
  Temporal Offset & $\ell\sim\mathcal{U}\{0,1,\ldots,8\}$ \\
  \midrule
  Teacher & Wan2.1 VAE (frozen) \\
  Student & LightX2V \texttt{lightvaew2\_1} (16 latent ch.) \\
  \midrule
  Distributed & 8 GPUs, DDP \\
  Global Batch Size & 128 \\
  Training Steps & 10,000 \\
  Precision / Seed & BFloat16 / 42 \\
  \midrule
  Optimizer / LR & AdamW / $1.0\times10^{-4}$ \\
  LR Scheduler & 1,000-step warm-up, cosine decay \\
  Betas / Decay / Clip & $(0.9,\,0.999)$ / $0.01$ / $1.0$ \\
  \bottomrule
  \end{tabularx}
  \caption{Settings for LightVAE distillation on Meta-World.}
  \label{tab:lightvae_metaworld_settings}
\end{table}

\subsection{Horizon-Conditioned Teacher Training}
  \label{app:wm_teacher_setup}

  \paragraph{Execution-Aligned Prediction.}
  The teacher directly models the skip-dynamics transition of
  Eq.~\eqref{eq:skip_dynamics},
  \begin{equation}
      \hat{o}_{t+h}
      =
      \mathcal{W}_{\phi}
      \left(
          o_t,\,
          M_{t,h},\,
          \bar h,\,
          x
      \right),
  \end{equation}
  where $M_{t,h}$ is the masked action prefix, $x$ is the task instruction,
  whose text tokens are precomputed once per task, and $\bar h$ follows
  Eq.~\eqref{eq:normalized_horizon} with $D=6$. We index each training pair by
  its source step, so the pair $(o_t,o_{t+h})$ here corresponds to
  $(o_{t-h},o_t)$ in the main text.

  \paragraph{Horizon and Action Conditioning.}
  Meta-World actions are four-dimensional, so we instantiate
  Eq.~\eqref{eq:masked_action_prefix} with $D=6$ slots and action dimension
  $m=4$, where the prefix $M_{t,h}\in\mathbb{R}^{6\times5}$ holds $[a_{t+j};1]$ in
  slots $j<h$ and $[\mathbf{0}_{4};0]$ in the remaining slots.
  Each slot is processed by a shared MLP together with a learned positional
  embedding. The resulting action tokens are concatenated with the task-text
  tokens and injected into every DiT block through cross-attention. The horizon
  scalar is encoded separately through the timestep and AdaLN modulation
  pathways.

  \paragraph{Multi-Horizon Training.}
  The teacher uses our action- and horizon-conditioned rectified-flow DiT. We
  initialize its inherited DiT weights from Cosmos-Predict2.5-2B
  and perform full-parameter post-training on Meta-World MT50, including the
  added conditioning pathways.

  Each training example is represented as the five-frame pseudo-video of
  Eq.~\eqref{eq:pseudo_video},
  \begin{equation}
      X_{t,h}
      =
      [o_t,o_{t+h},o_{t+h},o_{t+h},o_{t+h}],
  \end{equation}
  whose RGB frames are bilinearly resized to $256\times256$. The adapted
  LightVAE temporally compresses this sequence into two latent frames. The first
  latent frame provides the observation condition, whereas the second is the
  prediction target. Across all 20,000 teacher updates we uniformly sample
  $h\sim\mathcal{U}\{1,2,3,4,5,6\}$, keeping the six-slot action-prefix shape
  fixed and marking only its first $h$ slots valid.

  The teacher is optimized with the rectified-flow velocity-matching objective
  of Eq.~\eqref{eq:world_model_rf}, whose conditioning comprises the source
  observation, task text, action prefix, and forecast horizon. Flow times
  $\sigma$ are sampled from a logit-normal distribution, and the
  velocity-matching errors use uniform loss weights. Training and sampling omit
  classifier-free guidance, using one DiT forward pass per step.

 \begin{table}[!t]
  \centering
  \footnotesize
  \setlength{\tabcolsep}{4pt}
  \renewcommand{\arraystretch}{0.90}
  \begin{tabularx}{\linewidth}{@{}>{\raggedright\arraybackslash}p{0.34\linewidth}>{\raggedright\arraybackslash}X@{}}
  \toprule
  \textbf{Setting} & \textbf{Value} \\
  \midrule
  Dataset & Meta-World MT50 ($90\%$ / $10\%$ episode split) \\
  Prediction Target & $(o_t,a_{t:t+h-1},h)\rightarrow o_{t+h}$ \\
  Horizon Sampling & $h\sim\mathcal{U}\{1,2,3,4,5,6\}$ \\
  \midrule
  Denoiser & Rectified-flow DiT (Cosmos-Predict2.5-2B) \\
  Visual Tokenizer & Meta-World-adapted LightVAE \\
  Conditioning & 6-slot action prefix (cross-attn), horizon (AdaLN) \\
  CFG & None at training and inference \\
  \midrule
  Distributed & 8 GPUs, FSDP \\
  Batch / Updates & $512$ / 20,000 (BFloat16) \\
  \midrule
  Optimizer / LR & Fused AdamW / $4.32\times10^{-5}$ \\
  LR Scheduler & 100-step warm-up, linear to $1.73\times10^{-5}$ \\
  Betas / Decay / Clip & $(0.9,\,0.999)$ / $0.1$ / $0.1$ \\
  \bottomrule
  \end{tabularx}
  \caption{Meta-World world-model teacher settings.}
  \label{tab:wm_teacher_settings}
  \end{table}

\subsection{Few-Step World-Model Distillation}
  \label{app:wm_distillation}

  We use the distribution-matching component of DMD2~\citep{dmd2}, together
  with the TrigFlow time/noise parameterization, to distill the world-model
  teacher into the few-step student $\mathcal{W}_{\phi_S}$, resampling the
  number of denoising steps $N\sim\mathcal{U}\{1,2,3,4\}$ at every student
  update. The teacher is frozen, while both the student and an auxiliary
  fake-score network are initialized from the teacher weights. The student is
  optimized using the normalized distribution-matching gradient defined by the
  frozen teacher and the learned fake-score model, while the fake-score network
  is trained to denoise re-noised student samples. The two losses are equally
  weighted, and we omit the adversarial GAN loss of DMD2.

 \begin{table}[!t]
 \centering
  \footnotesize
  \setlength{\tabcolsep}{4pt}
  \renewcommand{\arraystretch}{0.90}
  \begin{tabularx}{\linewidth}{@{}>{\raggedright\arraybackslash}p{0.34\linewidth}>{\raggedright\arraybackslash}X@{}}
  \toprule
  \textbf{Setting} & \textbf{Value} \\
  \midrule
  Dataset & Meta-World MT50 \\
  Horizon / Steps & $h\sim\mathcal{U}\{1,\ldots,6\}$, $N\sim\mathcal{U}\{1,\ldots,4\}$ \\
  \midrule
  Student / Teacher & Same setup as Table~\ref{tab:wm_teacher_settings} \\
  CFG & Condition dropout $0$, teacher guidance $0$ \\
  \midrule
  Distributed & 8 GPUs, FSDP \\
  Batch / Iterations & 512 / 1,000 (BFloat16) \\
  Update Ratio & $1{:}4$ (200 / 800 student / fake-score) \\
  \midrule
  Optimizers / LRs & Fused AdamW / $1.0{\times}10^{-6}$ / $2.0{\times}10^{-7}$ \\
  LR Schedulers & 100-step warm-up, linear to $4.0{\times}10^{-7}$ / $8.0{\times}10^{-8}$ \\
  Betas / Decay / Clip & $(0.9,\,0.999)$ / $0.01$ / $1.0$ \\
  \bottomrule
  \end{tabularx}
  \caption{Settings for Meta-World world-model distillation.}
  \label{tab:wm_distillation_settings}
\end{table}

\subsection{Foresight-Aware VLA Adaptation}
\label{app:vla_adaptation_implementation}

Offline post-training implements
Eq.~\eqref{eq:vla_adaptation_objective}. For each eligible target frame
$(e,t)$, we sample and fix one horizon $h_{e,t}$ uniformly from
$\mathcal{F}_{\mathrm{adapt}}=\mathcal{F}_{\mathrm{WM}}=\{1,\ldots,6\}$,
covering all horizons supported by the world model. We generate the
corresponding
forecast once with the frozen student from the in-episode source image,
intervening actions, and task, and reuse that forecast throughout adaptation.
Training substitutes only the RGB input, preserving the target-time state,
prompt, and expert action, while frames without sufficient history keep the
real observation. Training starts from the same Meta-World-adapted $\pi_{0.5}$
policy used in the frozen-policy evaluation and updates all policy
parameters.

\begin{table}[!htb]
  \centering
  \footnotesize
  \setlength{\tabcolsep}{4pt}
  \renewcommand{\arraystretch}{0.90}
  \begin{tabularx}{\linewidth}{@{}>{\raggedright\arraybackslash}p{0.34\linewidth}>{\raggedright\arraybackslash}X@{}}
  \toprule
  \textbf{Setting} & \textbf{Value} \\
  \midrule
  Dataset & Meta-World MT50 \\
  Horizon Sampling & $h\sim\mathcal{U}\{1,\ldots,6\}$ (fixed per frame) \\
  \midrule
  Policy & $\pi_{0.5}$ (Meta-World-adapted init) \\
  Trainable Params & All (no adapters, unfrozen vision) \\
  \midrule
  Distributed & 8 GPUs, FSDP (full shard) \\
  Batch / Updates & 32 / 30,000 (seed 0) \\
  \midrule
  Optimizer / LR & AdamW / $2.5\times10^{-5}$ \\
  LR Scheduler & 1,000-step warm-up, cosine to $2.5\times10^{-6}$ \\
  $\beta$ / $\epsilon$ / Decay / Clip & $(0.9,\,0.95)$ / $10^{-8}$ / $10^{-10}$ / $1.0$ \\
  \bottomrule
  \end{tabularx}
  \caption{Settings for Meta-World VLA adaptation.}
  \label{tab:vla_adaptation_settings}
\end{table}

\end{document}